\documentclass[10pt,twocolumn,letterpaper]{article}
\pdfoutput=1  % arXiv: force pdflatex
\usepackage[T1]{fontenc}
\usepackage{cvpr}              % camera-ready (shows authors); use [review] for anonymous submission
\usepackage{times}

\def\confName{CVPR}
\def\confYear{2027}

\usepackage{graphicx}
\usepackage{amsmath}
\usepackage{amssymb}
\usepackage{booktabs}
\usepackage{multirow}
\usepackage{array}
\usepackage{xcolor}
\usepackage{colortbl}
\usepackage{makecell}
\usepackage{enumitem}
\usepackage{float}
\usepackage{stfloats}
\usepackage{placeins}
\usepackage{tikz}
\usepackage{pgfplots}
\pgfplotsset{compat=1.18}
\usetikzlibrary{arrows.meta,positioning,fit,backgrounds,calc,shapes.geometric,patterns}
\definecolor{cvprblue}{rgb}{0.21,0.49,0.74}
\definecolor{oursrow}{HTML}{EAF5E1}
\definecolor{ideablue}{HTML}{155289}
\usepackage[pagebackref,breaklinks,colorlinks,allcolors=cvprblue]{hyperref}
\usepackage{url}
\usepackage{etoc}   % appendix-only table of contents

\newcommand{\morph}{\textbf{ADePT}}
\newcommand{\best}[1]{{\bfseries\boldmath #1}}

\newcommand{\insightbox}[2]{%
  \par\smallskip\noindent
  \begingroup
  \setlength{\fboxsep}{5pt}%
  \fcolorbox{ideablue}{ideablue!5}{%
    \parbox{\dimexpr\linewidth-2\fboxsep-2\fboxrule\relax}{%
      \textbf{\textcolor{ideablue}{#1}}\quad #2}}%
  \endgroup\par\smallskip}
\definecolor{depthone}{HTML}{DCE8F5}
\definecolor{depthtwo}{HTML}{9DBCE0}
\definecolor{depththree}{HTML}{4F86C0}
\definecolor{depthfour}{HTML}{155289}

\begin{document}

\title{Learning When to Stop: Adaptive Depth for Spatial Gene Expression Prediction from Histology}

\author{%
Koushik Howlader\textsuperscript{1}\quad
Tirtho Roy\textsuperscript{1}\quad
Md Tauhidul Islam\textsuperscript{2}\quad
Wei Le\textsuperscript{1}\\[2pt]
\textsuperscript{1}Iowa State University, Iowa, USA\quad
\textsuperscript{2}Stanford University, CA, USA%
}
\maketitle

% \begin{abstract}
% Spatial transcriptomics measures gene expression at thousands of locations (spots) in a tissue section, but the assay remains costly, so recent methods predict spot-level expression from routine histology images. These methods apply the same number of network updates to every spot, although a slide contains both uniform regions and boundaries between tissue compartments. We propose ADePT, an adaptive-depth network in which a learned halting router decides, for each spot, whether the spot stops or receives another update. To the best of our knowledge, ADePT is the first adaptive-depth method for spatial gene expression prediction from histology. ADePT applies one block with shared weights repeatedly. The block combines attention over a fixed number of spatial neighbors of each spot with a pooled slide summary, so the attention cost is linear and not quadratic in the number of spots. On five HEST-1k cohorts, ADePT attains the highest mean Pearson correlation among seven methods on every gene-panel size and gene-selection strategy. On the 50-gene panel, ADePT executes $56.7\%$ fewer updates, averaged over cohorts, than a separately trained model that applies the same block architecture at a fixed depth of four. ADePT also has the highest mean accuracy on every organ held out of training.
% \end{abstract}

\begin{abstract}
    Spatial transcriptomics (ST) measures gene expression across tissue locations, but its experimental cost motivates predicting spatial expression from routine histology images. Existing approaches typically apply a fixed number of computational updates to every spot, although different locations may require different levels of refinement. We propose \morph{}, an adaptive-depth model that learns when to stop refining each spot. ADePT repeatedly applies a shared Transformer block that integrates spatial-neighborhood information with pooled slide-level context. A learned halting router determines the number of refinement steps for each spot while retaining completed representations as context for neighboring locations. Across five ST cohorts, ADePT achieves the highest mean Pearson correlation (PCC) among the evaluated state-of-the-art methods, consistently across gene-panel sizes and selection strategies. Compared with fixed-depth refinement ($K=4$), ADePT reduces the mean cohort-level number of updates per spot by $56.7\%$ while maintaining comparable prediction accuracy and achieving lower inference latency on four of five cohorts. ADePT also has the highest mean PCC on every organ held out of training.
\end{abstract}

\etocdepthtag.toc{mainbody}
\section{Introduction}

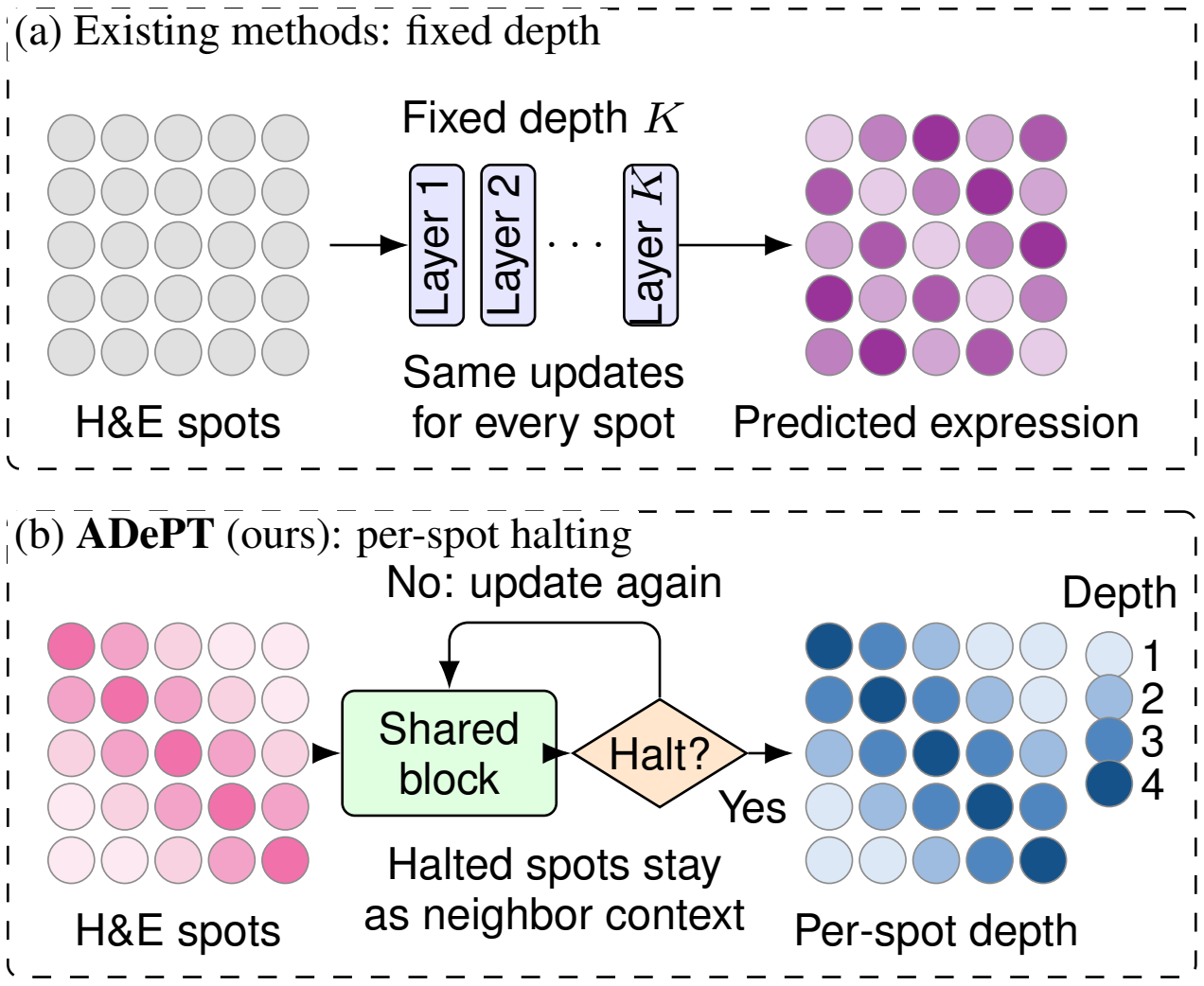
\begin{figure}[t]
\centering
\resizebox{\linewidth}{!}{%
\begin{tikzpicture}[
  font=\sffamily\scriptsize,
  >={Latex[length=1.6mm]},
  spot/.style={circle,draw=black!45,line width=0.25pt,minimum size=2.6mm,inner sep=0pt},
  layer/.style={draw,rounded corners=1.5pt,minimum width=3.0mm,minimum height=9mm,fill=blue!10,inner sep=0pt},
  blk/.style={draw,rounded corners=2pt,align=center,minimum width=12mm,minimum height=7mm,fill=green!12},
  rtr/.style={draw,diamond,aspect=1.6,inner sep=0.6pt,fill=orange!20,align=center},
  panel/.style={draw,dashed,rounded corners=2pt,inner sep=3pt},
  lab/.style={font=\sffamily\scriptsize},
]
\definecolor{d1}{HTML}{DCE8F5}
\definecolor{d2}{HTML}{9DBCE0}
\definecolor{d3}{HTML}{4F86C0}
\definecolor{d4}{HTML}{155289}
% (a) existing methods
\begin{scope}[shift={(0,0)}]
  \foreach \i in {0,...,4}{\foreach \j in {0,...,4}{
     \node[spot,fill=black!12] at (\i*0.3,-\j*0.3) {};}}
  \node[lab,below] at (0.6,-1.38) {H\&E spots};
  \node[layer] (L1) at (2.05,-0.6) {};
  \node[layer] (L2) at (2.45,-0.6) {};
  \node[lab] (L3) at (2.85,-0.6) {$\cdots$};
  \node[layer] (L4) at (3.25,-0.6) {};
  \node[lab,rotate=90] at (L1) {Layer 1};
  \node[lab,rotate=90] at (L2) {Layer 2};
  \node[lab,rotate=90] at (L4) {Layer $K$};
  \draw[->] (1.45,-0.6) -- (L1.west);
  \node[lab,above=0pt] at ($(L1.north)!0.5!(L4.north)$) {Fixed depth $K$};
  \node[lab,below=1pt,align=center] at ($(L1.south)!0.5!(L4.south)$) {Same updates\\for every spot};
  \draw[->] (L4.east) -- (4.05,-0.6);
  \foreach \i in {0,...,4}{\foreach \j in {0,...,4}{
     \pgfmathsetmacro{\c}{mod(\i*7+\j*3,5)*15+20}
     \node[spot,fill=violet!\c] at (4.25+\i*0.3,-\j*0.3) {};}}
  \node[lab,below] at (4.85,-1.38) {Predicted expression};
\end{scope}
\node[panel,fit={(-0.25,0.62) (6.2,-1.75)},label={[anchor=north west,font=\scriptsize,fill=white,inner sep=1pt]north west:(a) Existing methods: fixed depth}] {};
% (b) ours
\begin{scope}[shift={(0,-2.85)}]
  \foreach \i in {0,...,4}{\foreach \j in {0,...,4}{
     \pgfmathtruncatemacro{\dd}{abs(\i-\j)}
     \pgfmathsetmacro{\c}{ifthenelse(\dd==0,70,ifthenelse(\dd==1,45,ifthenelse(\dd==2,22,10)))}
     \node[spot,fill=magenta!\c] at (\i*0.3,-\j*0.3) {};}}
  \node[lab,below] at (0.6,-1.38) {H\&E spots};
  \node[blk] (B) at (2.12,-0.6) {Shared\\block};
  \node[rtr] (R) at (3.3,-0.6) {Halt?};
  \draw[->] (1.45,-0.6) -- (B.west);
  \draw[->] (B.east) -- (R.west);
  \draw[->,rounded corners=3pt] (R.north) -- ++(0,0.42) -| node[lab,pos=0.25,above=-1pt] {No: update again} (B.north);
  \node[lab,below=2pt,align=center] at ($(B.south)!0.5!(R.south)$) {Halted spots stay\\as neighbor context};
  \draw[->] (R.east) -- node[lab,below=2.5pt,pos=0.1] {Yes} (4.05,-0.6);
  \foreach \i in {0,...,4}{\foreach \j in {0,...,4}{
     \pgfmathtruncatemacro{\dd}{abs(\i-\j)}
     \pgfmathtruncatemacro{\dep}{ifthenelse(\dd==0,4,ifthenelse(\dd==1,3,ifthenelse(\dd==2,2,1)))}
     \node[spot,fill=d\dep] at (4.25+\i*0.3,-\j*0.3) {};}}
  \node[lab,below] at (4.85,-1.38) {Per-spot depth};
  \foreach \k in {1,...,4}{
     \node[spot,fill=d\k] (lg\k) at (5.82,-0.05-\k*0.24+0.24) {};
     \node[lab,anchor=west,inner sep=1pt] at (lg\k.east) {\k};}
  \node[lab,anchor=south,align=center] at (5.88,0.04) {Depth};
\end{scope}
\node[panel,fit={(-0.25,-2.2) (6.2,-4.6)},label={[anchor=north west,font=\scriptsize,fill=white,inner sep=1pt]north west:(b) \morph{} (ours): per-spot halting}] {};
\end{tikzpicture}%
}
\caption{\textbf{Fixed and adaptive depth.} (a) Existing spatial models apply the same number of updates to every spot. (b) \morph{} applies one shared block repeatedly, and a halting router determines the number of updates per spot. The depth pattern in (b) is a schematic and not a measured result. H\&E: hematoxylin and eosin.}
\label{fig:teaser}
\end{figure}

Gene expression varies across a tissue section: a tumor region, its margin and the surrounding stroma express different genes. Spatial transcriptomics measures this variation by mapping expression to tissue locations, called spots~\cite{staahl2016visualization}. Measuring expression at many spots remains costly and experimentally demanding. Hematoxylin and eosin (H\&E) slides, in contrast, are produced routinely, and their tissue morphology provides information about molecular state~\cite{chen2024stimage,jaume2024hest}. Recent methods therefore learn to predict the expression profile of each spot from the H\&E image.

Patch-level regression learns from pairs of histology patches and expression profiles~\cite{he2020stnet}, graph and transformer models add information from nearby tissue~\cite{zeng2022hist2st}, and cross-modal retrieval aligns image and expression representations~\cite{xie2023bleep}. However, these models apply a fixed number of updates to every spot (Fig.~\ref{fig:teaser}a). A spot in a uniform region receives the same computation as a spot at a boundary between tissue compartments, although the boundary spot may require more context.

A deeper conventional transformer adds separate parameters for each layer, and global self-attention compares every spot with every other spot on a slide. We therefore reuse one shared block, restrict attention to nearby spots, and allow each spot to stop early. The stopping decision must be made from histology features available at test time and cannot use the expression values that are being predicted.

We formulate spatial gene expression prediction as a \textbf{per-spot adaptive computation} task and propose \morph{} (Fig.~\ref{fig:teaser}b; Fig.~\ref{fig:arch}). \morph{} represents each H\&E patch with frozen embeddings from two pathology foundation models, UNI and CONCH~\cite{chen2024uni,lu2024conch}, and connects spots by spatial proximity. One shared block combines attention over the spatial neighbors of each spot with an attention-pooled slide summary, so the attention cost is linear in the number of spots for a fixed neighbor count. After each update, a \textbf{halting router} decides per spot whether to continue. \emph{Halted spots do not receive further updates and remain available as context for their neighbors.}

We evaluate \morph{} on five organ cohorts of HEST-1k~\cite{jaume2024hest}, a public collection of paired histology and spatial transcriptomics samples. The evaluation answers five questions: (\textbf{RQ1}) how accurately \morph{} predicts spatial gene expression, (\textbf{RQ2}) whether adaptive depth preserves accuracy with fewer updates, (\textbf{RQ3}) whether fewer updates reduce measured inference cost, (\textbf{RQ4}) which components of \morph{} contribute to accuracy, and (\textbf{RQ5}) how well \morph{} transfers to organs absent from training. Our contributions are as follows:
\begin{enumerate}[label=\textbf{(\arabic*)},leftmargin=1.9em,itemsep=1pt,topsep=2pt]
    \item \textbf{Adaptive depth for spatial expression prediction.} \morph{} applies one shared local--slide block repeatedly, and a halting router learns how many updates each spot receives.
    \item \textbf{Accuracy.} \morph{} attains the highest mean Pearson correlation among seven methods on three gene-panel sizes and two further gene-selection strategies (Table~\ref{tab:panel_strategy}; see detail in the \hyperref[app:start]{Appendix}), and it attains the highest mean correlation on every held-out organ, where its gain over the strongest baseline is not significant (Fig.~\ref{fig:looo}).
    \item \textbf{Efficiency.} On the 50-gene panel, \morph{} executes $57\%$ fewer updates, on average over the five cohorts, than a separately trained model that applies the same block architecture at a fixed depth of four. The two models have the same mean correlation to three decimals (Fig.~\ref{fig:tradeoff}). It lowers measured floating-point operations (FLOPs) on all five cohorts (see detail in the \hyperref[app:start]{Appendix}) and latency on four (Fig.~\ref{fig:efficiency}).
\end{enumerate}

\section{Related Work}

\noindent\textbf{Spatial gene expression prediction from histology.}\quad
Because spatial transcriptomics is costly, recent studies predict spatial gene expression from H\&E images~\cite{jaume2024hest,chen2024stimage}. ST-Net~\cite{he2020stnet} fine-tunes a pretrained convolutional network on pairs of patches and expression profiles. HisToGene~\cite{pang2021histogene} adds spatial context with a Vision Transformer, and Hist2ST~\cite{zeng2022hist2st} models dependencies among neighboring spots with a graph network. EGN~\cite{yang2023egn} selects similar exemplars to guide the prediction for each spot. BLEEP~\cite{xie2023bleep} aligns image and expression embeddings through contrastive learning. TRIPLEX~\cite{chung2024triplex} combines features at multiple resolutions. STEM~\cite{zhu2025diffusion} formulates prediction as conditional diffusion, and HyperST~\cite{zhang2026hyperst} learns hierarchical representations in hyperbolic space. iStar~\cite{zhang2024istar} integrates histology with spatial measurements to predict expression at super-resolution. Pathology foundation models such as UNI~\cite{chen2024uni} and CONCH~\cite{lu2024conch} provide transferable patch features for these predictors. The methods above use the same depth for every spot. \morph{} learns how many updates each spot receives.

\noindent\textbf{Adaptive computation.}\quad
Adaptive-depth models determine the amount of computation per input. Adaptive Computation Time~\cite{graves2016act} learns a halting policy for recurrent networks, and PonderNet~\cite{banino2021pondernet} formulates the halting policy as a probabilistic model with a prior on the number of updates. Universal Transformers~\cite{dehghani2019universal} apply one weight-shared transformer block repeatedly and halt each position separately, and Relaxed Recursive Transformers~\cite{bae2025recursive} share parameters across repeated blocks. In vision, DynamicViT~\cite{rao2021dynamicvit} prunes image tokens progressively, and A-ViT~\cite{yin2022avit} learns a halting score for each image token of a Vision Transformer. \morph{} differs in two respects. First, a halted spot is not removed: its state remains readable by its active neighbors and by the slide summary. Second, attention is restricted to a spatial neighbor graph over the thousands of spots of a slide and is not global.

\section{Method}

\begin{figure*}[t]
\centering
\resizebox{\textwidth}{!}{%
\begin{tikzpicture}[
  font=\sffamily\small,
  >={Triangle[length=2.4mm,width=2.2mm]},
  flow/.style={->,draw=navy,line width=1.3pt},
  thinflow/.style={->,draw=navy,line width=0.9pt},
  comp/.style={draw=navy,line width=0.8pt,fill=white,align=center,inner sep=3pt},
  dgrp/.style={draw=navy,line width=0.7pt,dashed,align=center,inner sep=3pt},
  key/.style={draw=navy,line width=1.6pt,fill=lightb,align=center,inner sep=4pt},
  ttl/.style={font=\sffamily\bfseries\normalsize,align=center,anchor=south},
  note/.style={font=\sffamily\small,align=center},
  spot/.style={circle,draw=black!35,line width=0.25pt,inner sep=0pt,minimum size=3.4mm},
  cell/.style={draw=white,line width=0.6pt,minimum width=4.2mm,minimum height=3.6mm,inner sep=0pt},
]
\definecolor{navy}{HTML}{155289}\definecolor{lightb}{HTML}{EEF4FB}
\definecolor{g1}{HTML}{246808}\definecolor{g2}{HTML}{4EA00E}\definecolor{g3}{HTML}{80D61C}
\definecolor{g4}{HTML}{B8EE30}\definecolor{y1}{HTML}{FFEB3D}\definecolor{o1}{HTML}{FDAB37}
\definecolor{o2}{HTML}{E7872B}\definecolor{r1}{HTML}{E8452C}
\definecolor{dp1}{HTML}{DCE8F5}\definecolor{dp2}{HTML}{9DBCE0}\definecolor{dp3}{HTML}{4F86C0}\definecolor{dp4}{HTML}{155289}
\colorlet{he}{magenta!35}\colorlet{nuc}{violet!70!black}
\def\figYT{1.15}\def\figYB{-1.35}

%==================== Inputs: H&E WSI + spot-coordinate file ====================
\node[inner sep=0pt,draw=black!60,line width=0.4pt] (wsi) at (1.3,0.95)
  {\includegraphics[width=1.7cm,height=2.1cm,trim=4bp 80.4bp 657bp 68bp,clip]{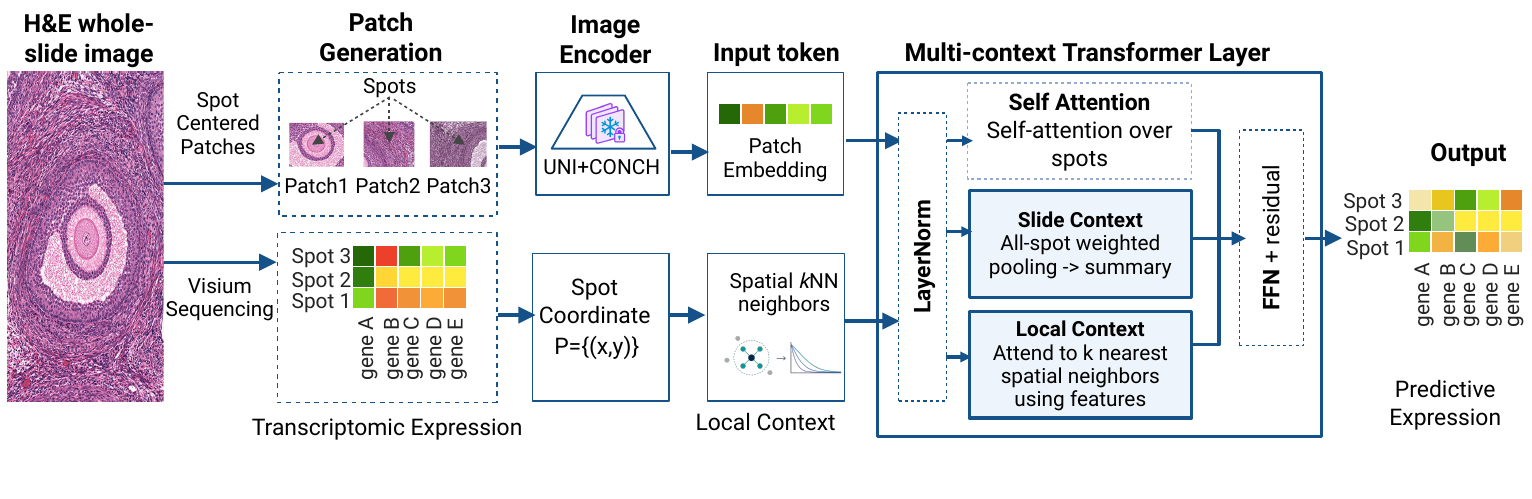}};
\foreach \dx/\dy/\k in {-0.011/0.034/1,-0.482/0.655/2,0.482/-0.609/3}{\draw[yellow!90!orange,line width=0.8pt] ($(wsi.center)+(\dx-0.23,\dy-0.23)$) rectangle ++(0.46,0.46);}
\node[font=\sffamily\scriptsize,anchor=north] at (wsi.south) {H\&E slide};
% spot-coordinate file icon (folded corner)
\begin{scope}[shift={(1.3,\figYB)}]
  \draw[navy,line width=0.8pt,fill=white] (-0.85,-0.5) -- (-0.85,0.5) -- (0.6,0.5) -- (0.85,0.25) -- (0.85,-0.5) -- cycle;
  \draw[navy,line width=0.6pt] (0.6,0.5) -- (0.6,0.25) -- (0.85,0.25);
  \node[font=\sffamily\scriptsize\bfseries,anchor=west] at (-0.78,0.3) {spots.csv};
  \node[font=\ttfamily\tiny,anchor=north west,align=left,inner sep=0pt] at (-0.75,0.12) {id,\,x,\,y\\s1,\,412,\,87\\s2,\,430,\,91};
\end{scope}
\node[font=\sffamily\scriptsize,anchor=north] at (1.3,\figYB-0.55) {Spot coordinates};
\node[ttl] at (1.3,2.15) {Inputs};

% split arrows
\draw[flow] (wsi.east|-0,\figYT) -- node[note,above,font=\sffamily\footnotesize,pos=0.62] {Crop} (3.55,\figYT);
\draw[flow] (2.2,\figYB) -- node[note,above,font=\sffamily\footnotesize,pos=0.68] {Read} (3.55,\figYB);
\draw[thinflow,dashed] (2.6,\figYB) -- node[font=\sffamily\scriptsize,right,pos=0.45,inner sep=1.5pt] {Centers} (2.6,\figYT-0.06);

%==================== Spot inputs ====================
\node[dgrp,minimum width=27.5mm,minimum height=18mm] (pg) at (4.95,\figYT) {};
\foreach \k/\x/\tl/\tb/\tr/\tt in {1/4.1/30.5/117.4/684.5/102,2/4.95/10/144.4/705/75,3/5.8/52/89.4/663/130}{
  \node[inner sep=0pt,draw=black!60,line width=0.4pt] at (\x,\figYT+0.2) {\includegraphics[width=0.62cm,trim=\tl bp \tb bp \tr bp \tt bp,clip]{figures/spotbiomor_overview.pdf}};
  \node[font=\sffamily\scriptsize] at (\x,\figYT-0.42) {P\k};}
\node[comp,minimum width=26mm,minimum height=16mm] (pc) at (4.95,\figYB) {Spot\\coordinates\\[1pt]$\mathbf{P}=\{(x,y)\}$};
\node[ttl] at (4.95,2.15) {Spot Inputs};

%==================== Frozen encoder / spatial graph ====================
\node[comp,minimum width=25mm,minimum height=18mm] (enc) at (8.05,\figYT) {};
\draw[navy,line width=1pt,fill=white] (7.35,\figYT-0.25) -- (8.75,\figYT-0.25) -- (8.45,\figYT+0.65) -- (7.65,\figYT+0.65) -- cycle;
\begin{scope}[shift={(8.05,\figYT+0.2)},draw=cyan!60!blue,line width=0.9pt]
  \foreach \a in {0,60,120}{\draw[cyan!60!blue,line width=0.9pt] (\a:-0.28) -- (\a:0.28);}
  \foreach \a in {0,60,...,300}{\draw[cyan!60!blue,line width=0.7pt] (\a:0.17) -- ++(\a+40:0.08) (\a:0.17) -- ++(\a-40:0.08);}
\end{scope}
\node[font=\sffamily\small] at (8.05,\figYT-0.58) {UNI + CONCH};
\node[comp,minimum width=25mm,minimum height=17mm] (knn) at (8.05,\figYB) {};
\begin{scope}[shift={(7.45,\figYB-0.3)}]
  \draw[teal!70!black,dashed,line width=0.4pt] (0,0) circle (0.42);
  \foreach \a in {40,140,220,320}{\draw[navy,line width=0.6pt] (0,0) -- (\a:0.32); \fill[teal!70!black] (\a:0.32) circle (0.07);}
  \fill[navy] (0,0) circle (0.08);
  \foreach \a/\r in {160/0.58,200/0.55}{\fill[black!35] (\a:\r) circle (0.05);}
\end{scope}
\begin{scope}[shift={(8.1,\figYB-0.68)}]
  \draw[black!60,line width=0.4pt] (0,0) -- (0,0.7) (0,0) -- (0.8,0);
  \draw[navy,line width=0.6pt] plot[domain=0:0.85,samples=20] (\x,{0.72*exp(-6*\x)});
  \draw[teal,line width=0.6pt] plot[domain=0:0.85,samples=20] (\x,{0.72*exp(-3*\x)});
  \draw[blue!50,line width=0.6pt] plot[domain=0:0.85,samples=20] (\x,{0.72*exp(-1.4*\x)});
\end{scope}
\node[font=\sffamily\small] at (8.05,\figYB+0.55) {$k$NN graph};
\node[ttl] at (8.05,2.15) {Encoder and Graph};
\node[note,font=\sffamily\footnotesize] at (8.05,\figYB-1.1) {Radial-basis distance encoding};
\draw[flow] (pg.east) -- (enc.west);
\draw[flow] (pc.east) -- (knn.west);

%==================== Input tokens ====================
\node[comp,minimum width=24mm,minimum height=18mm] (tok) at (11.05,\figYT) {};
\foreach \c [count=\n] in {g1,o2,g2,g4,g3}{\node[cell,fill=\c] at (9.79+\n*0.42,\figYT+0.4) {};}
\node[font=\sffamily\small,align=center] at (11.05,\figYT-0.32) {Projection\\$\mathbf{X}^{(0)}$};
\node[ttl] at (11.05,2.15) {Input Tokens};
\draw[flow] (enc.east) -- (tok.west);

%==================== Adaptive-depth recursion ====================
\node[draw=navy,line width=1.6pt,minimum width=81mm,minimum height=47mm] (rec) at (16.8,-0.3) {};
\node[ttl] at (16.8,2.15) {Adaptive-Depth Recursion};
\node[key,minimum width=30mm,minimum height=25mm] (blk) at (14.95,-0.15)
  {\textbf{Shared Block} $\boldsymbol{\mathcal{B}}$\\[3pt]Local $k$NN attention\\+ slide summary\\+ feed-forward, residual};
\node[key,minimum width=27mm,minimum height=25mm] (rt) at (19.15,-0.15)
  {\textbf{Halting Router}\\[2pt]$h_i^{(t)}=\sigma(r(\cdot))$\\Halt if $h_i^{(t)}>\gamma$};
\draw[flow] (blk.east) -- node[note,above,font=\sffamily\scriptsize,align=center,inner sep=1pt] {$\mathbf{x}_i^{(t)}$\\$\mathbf{l}_i^{(t)},\mathbf{g}^{(t)}$} (rt.west);
\draw[thinflow] (rt.north) -- ++(0,0.42) -| node[note,pos=0.25,above,font=\sffamily\footnotesize] {Active: $t\leftarrow t{+}1$ (up to $K{=}4$)} (blk.north);
\draw[thinflow,dashed] (rt.south) -- ++(0,-0.42) -| node[note,pos=0.25,below,font=\sffamily\footnotesize] {Halted: frozen, used only as context} (blk.south);
% inputs into recursion
\draw[flow] (tok.east) -- (rec.west|-tok.east) -- ++(0.2,0) |- ($(blk.west)+(0,0.35)$);
\draw[flow] (knn.east) -- (rec.west|-knn.east) -- ++(0.35,0) |- ($(blk.west)+(0,-0.35)$);

%==================== Output (aligned with the recursion box) ====================
\node[dgrp,minimum width=34.5mm,minimum height=47mm] (outb) at (24.23,-0.3) {};
\node[ttl] at (24.23,2.15) {Output};
\begin{scope}[shift={(22.65,1.76)}]
  \foreach \r [count=\j] in {{dp1,dp2,dp4,dp3,dp1},{dp2,dp4,dp3,dp1,dp1},{dp4,dp3,dp2,dp2,dp1}}{
    \foreach \c [count=\i] in \r {\node[cell,fill=\c] at (\i*0.42,-\j*0.36) {};}}
  \foreach \s [count=\j] in {3,2,1}{\node[font=\sffamily\scriptsize,anchor=west] at (2.35,-\j*0.36) {Spot \s};}
  \node[font=\sffamily\scriptsize,anchor=south] at (1.26,-0.17) {Per-spot depth $d_i$};
\end{scope}
\begin{scope}[shift={(22.65,-0.2)}]
  \foreach \r [count=\j] in {{y1,o1,g2,g4,o2},{g1,g4,y1,y1,y1},{g3,o1,g2,o1,o1}}{
    \foreach \c [count=\i] in \r {\node[cell,fill=\c] at (\i*0.42,-\j*0.36) {};}}
  \foreach \s [count=\j] in {3,2,1}{\node[font=\sffamily\scriptsize,anchor=west] at (2.35,-\j*0.36) {Spot \s};}
  \foreach \g [count=\i] in {A,B,C,D,E}{\node[font=\sffamily\scriptsize,rotate=90,anchor=east] at (\i*0.42,-1.32) {Gene \g};}
  \node[font=\sffamily\scriptsize,anchor=south] at (1.26,-0.17) {Predicted expression $\hat{\mathbf{Y}}$};
\end{scope}
\draw[thinflow,dashed] (rt.east|-0,1.04) -- node[note,above,font=\sffamily\scriptsize,pos=0.6] {$d_i$} (22.84,1.04);
\draw[flow] (rt.east|-0,-0.92) -- node[note,above,font=\sffamily\scriptsize,pos=0.44] {Linear head} (22.84,-0.92);
\end{tikzpicture}%
}
\caption{\textbf{Overview of \morph{}.} Frozen UNI and CONCH encoders embed spot-centered patches, and spot coordinates define a spatial $k$-nearest-neighbor graph. One shared block is applied up to $K{=}4$ times; after each update the halting router stops or continues each spot, and a linear head maps the final state of each spot to gene expression. The recursion is shown at inference.}
\label{fig:arch}
\end{figure*}

\morph{} maps frozen spot-level histology features and spot coordinates to spatial gene expression, one slide at a time (Fig.~\ref{fig:arch}). The model has four parts: a spatial neighbor graph (Sec.~\ref{sec:graph}), one shared block that combines local neighbor attention with a pooled slide summary (Sec.~\ref{sec:block}), a recursion that applies the block up to $K$ times under a per-spot halting router (Sec.~\ref{sec:mor}), and a correlation-aware loss (Sec.~\ref{sec:loss}).

\subsection{Problem Setup}
For a slide with $N$ spots, let $\mathbf{F}=[\mathbf{f}_1,\ldots,\mathbf{f}_N]^\top\in\mathbb{R}^{N\times d_{\mathrm{in}}}$ denote frozen pathology features and $\mathbf{P}=[\mathbf{p}_1,\ldots,\mathbf{p}_N]^\top\in\mathbb{R}^{N\times2}$ denote the spot coordinates. The target $\mathbf{Y}\in\mathbb{R}^{N\times G}$ contains $\log(1+x)$-transformed expression for $G$ genes. We learn $f_\theta:(\mathbf{F},\mathbf{P})\mapsto\hat{\mathbf{Y}}$. The model accepts a variable number of spots and does not require expression measurements at test time. Each $\mathbf{f}_i$ is the concatenation of frozen UNI~\cite{chen2024uni} and CONCH~\cite{lu2024conch} embeddings ($d_{\mathrm{in}}=1536$).

\subsection{Spatial Neighborhood Construction}
\label{sec:graph}
For each spot $i$ we take its $k$ nearest neighbors $\mathcal{N}(i)$, excluding the spot itself, under the Euclidean distance $D_{ij}=\lVert\mathbf{p}_i-\mathbf{p}_j\rVert_2$. Each selected distance is encoded with 16 radial basis functions (RBFs), $\phi_n(D_{ij})=\exp(-\beta_n D_{ij}^2)$ for $n=1,\ldots,16$, with $\beta_n$ log-spaced in $[10^{-3},10^{1}]$. The neighbor search runs once per slide in $\mathcal{O}(N\log N)$ time with a KD-tree.

\subsection{Shared Local--Slide Refinement Block}
\label{sec:block}
Input features are projected to hidden width $c$, $\mathbf{X}^{(0)}=\mathbf{F}W_{\mathrm{in}}+\mathbf{b}_{\mathrm{in}}$. One application of the block $\mathcal{B}(\mathbf{X})$ first computes $\mathbf{Z}=\operatorname{LN}(\mathbf{X})$, where $\operatorname{LN}$ is layer normalization, and passes $\mathbf{Z}$ through two pathways.

\noindent\textbf{Local neighbor attention.}\quad
In the first pathway, each spot attends to its $k$ neighbors using content and distance. For head $m\in\{1,\ldots,M\}$, the attention weights are
\begin{equation}
\alpha_{ij}^{m}=\operatorname{softmax}_{j\in\mathcal{N}(i)}\!\left(
\frac{(\mathbf{q}_i^{m})^\top\mathbf{k}_j^{m}}{\sqrt{c/M}}
+ b_m\!\left(\boldsymbol\phi(D_{ij})\right)\right),
\label{eq:attn}
\end{equation}
where $\mathbf{q}_i^{m}$ and $\mathbf{k}_j^{m}$ are query and key projections of $\mathbf{Z}$, and $b_m$ is a learned linear map from the 16 RBF values to one logit bias per head. The local message $\mathbf{L}$ is computed by concatenating the per-head weighted value sums and applying an output projection. This attention costs $\mathcal{O}(Nk)$.

\noindent\textbf{Attention-pooled slide summary.}\quad
The second pathway summarizes the slide. A learned scalar scoring function $s$ produces weights $a_i=\exp(s(\mathbf{z}_i))/\sum_{j=1}^{N}\exp(s(\mathbf{z}_j))$, and the slide summary is
\begin{equation}
\mathbf{g}=W_g\left(\sum_{i=1}^{N}a_i\mathbf{z}_i\right)+\mathbf{b}_g .
\label{eq:slide}
\end{equation}
The summary is broadcast to every spot as $\mathbf{S}$ and is recomputed from the current spot states at each update. It provides slide-level context in $\mathcal{O}(N)$ without pairwise attention.

Both pathways are added to the residual stream, and a pre-norm two-layer feed-forward network (FFN) with expansion factor four and Gaussian error linear unit (GELU) activation is then applied:
\begin{align}
\widetilde{\mathbf{X}}
  &=\mathbf{X}+\mathbf{L}+\mathbf{S},\\
\mathcal{B}(\mathbf{X})
  &=\widetilde{\mathbf{X}}+
    \operatorname{FFN}\!\left(\operatorname{LN}(\widetilde{\mathbf{X}})\right).
\end{align}

\subsection{Adaptive-Depth Recursion with Per-Spot Halting}
\label{sec:mor}

\insightbox{Core idea.}{\morph{} applies the \emph{same} block $\mathcal{B}$ up to $K$ times, and a per-spot halting router decides how many updates each spot receives. A halted spot is frozen and is not updated again, and it remains readable as context for active neighbors.}

\noindent\textbf{Recursion and halting.}\quad
Let $\mathbf{x}_i^{(t)}=\mathcal{B}(\mathbf{X}^{(t-1)})_i$ be the state of spot $i$ after update $t$. After each update, the halting router outputs a probability
\begin{equation}
h_i^{(t)}=\sigma\!\bigl(r([\,\mathbf{x}_i^{(t)},\,\mathbf{l}_i^{(t)},\,\mathbf{g}^{(t)}\,])\bigr),
\label{eq:halt}
\end{equation}
where $r$ is a small multilayer perceptron that reads the updated state of the spot, its local message $\mathbf{l}_i^{(t)}$ (row $i$ of $\mathbf{L}$ at update $t$) and the slide summary $\mathbf{g}^{(t)}$ (see detail in the \hyperref[app:start]{Appendix}). The final layer of $r$ is initialized to zero with bias $-3$, so $h_i^{(t)}\approx0.05$ at the start of training and the initial exit distribution places most of its mass on the last update.

\noindent\textbf{Differentiable training.}\quad
A hard stop is not differentiable. During training, \morph{} therefore applies all $K$ updates to every spot and converts the halting probabilities into a distribution over exit steps. We use the exit distribution of PonderNet~\cite{banino2021pondernet} without its regularization prior:
\begin{equation}
\begin{aligned}
w_i^{(t)} &= h_i^{(t)}
\prod_{u<t}(1-h_i^{(u)}), \quad t<K,\\
w_i^{(K)} &= \prod_{u<K}(1-h_i^{(u)}).
\end{aligned}
\label{eq:exit}
\end{equation}
The training representation is the weighted sum $\bar{\mathbf{x}}_i=\sum_{t=1}^{K}w_i^{(t)}\mathbf{x}_i^{(t)}$, so the gradient of the prediction loss is propagated to the router through $w_i^{(t)}$.

\noindent\textbf{Discrete inference.}\quad
At inference, each spot stops at the first update $t$ with $h_i^{(t)}>\gamma$, or at the maximum depth $K$. The depth $d_i$ of the spot is the index of that update, so depth equals the number of executed block applications. The state of a halted spot is frozen and receives no further updates, so $\mathbf{X}^{(t)}$ holds the frozen states of halted spots and the updated states of active spots. A halted spot still contributes to the attention of its neighbors and to the slide summary. The prediction is $\hat{\mathbf{y}}_i=W_{\mathrm{out}}\operatorname{LN}(\bar{\mathbf{x}}_i)+\mathbf{b}_{\mathrm{out}}$ during training and $\hat{\mathbf{y}}_i=W_{\mathrm{out}}\operatorname{LN}(\mathbf{x}_i^{(d_i)})+\mathbf{b}_{\mathrm{out}}$ at inference. Halting reduces computation only at inference, because training executes all $K$ updates. Training and inference also differ in the neighbor states that a spot reads. During training, every neighbor has received the same number of updates. At inference, a halted neighbor is read at its frozen state. Evaluating the trained models with soft exits and with hard halting gives the same mean accuracy to three decimals (see detail in the \hyperref[app:start]{Appendix}).

\subsection{Training Objective}
\label{sec:loss}
We train \morph{} with the mean squared error (MSE) and a gene-wise Pearson correlation term:
\begin{equation}
\mathcal{L} =
\mathrm{MSE}(\hat{\mathbf{Y}}, \mathbf{Y})
+ \lambda \left(
1 - \frac{1}{|\mathcal{V}|}
\sum_{v \in \mathcal{V}} \rho_v
\right),
\label{eq:loss}
\end{equation}
where $\rho_v$ is the Pearson correlation between the predicted and measured expression of gene $v$ across the spots of a slide, $\mathcal{V}$ contains the genes with nonzero measured variance, and $\lambda=0.5$. The MSE term penalizes errors in the magnitude of the predictions, and the correlation term penalizes disagreement in the spot-to-spot pattern. We use no explicit penalty on the number of updates; the executed depth results from the prediction loss, the router initialization and the threshold $\gamma$. We set $K=4$, $k=8$ and $\gamma=0.5$. The sweeps over $k$ and $\gamma$ (see detail in the \hyperref[app:start]{Appendix}) are evaluated on the test folds, so they measure sensitivity and are not an unbiased selection procedure.

\begin{table*}[t]
\centering
\setcounter{table}{0}
\caption{\textbf{Within-organ accuracy on 50-, 100- and 150-gene HVG panels.} Per-cohort PCC is the mean $\pm$ standard deviation (SD) over three seeds; averages are over the five cohorts. Best in \best{bold}; \morph{} rows are shaded.}
\label{tab:panel_strategy}
\setlength{\tabcolsep}{3pt}
\renewcommand{\arraystretch}{1.0}
\resizebox{1.00\linewidth}{!}{%
\begin{tabular}{llrrrrrrrr}
\toprule
Panel & Model & IDC & CCRCC & PAAD & PRAD & SKCM & PCC Avg. $\uparrow$ & MSE Avg. $\downarrow$ & MAE Avg. $\downarrow$ \\
\midrule
\multirow{7}{*}{\textbf{HVG-50}} & ST-Net & $0.551{\pm}0.01$ & $0.163{\pm}0.02$ & $0.366{\pm}0.03$ & $0.287{\pm}0.02$ & $0.661{\pm}0.01$ & $0.406$ & $1.730$ & $0.892$ \\
 & Hist2ST & $0.305{\pm}0.11$ & $0.180{\pm}0.03$ & $0.248{\pm}0.04$ & $0.323{\pm}0.01$ & $0.523{\pm}0.00$ & $0.316$ & $1.513$ & $0.866$ \\
 & BLEEP & $0.519{\pm}0.00$ & $0.175{\pm}0.02$ & $0.412{\pm}0.03$ & $0.346{\pm}0.01$ & $0.650{\pm}0.00$ & $0.420$ & $1.257$ & $0.792$ \\
 & STEM & $0.434{\pm}0.00$ & $0.118{\pm}0.01$ & $0.233{\pm}0.02$ & $0.207{\pm}0.02$ & $0.461{\pm}0.02$ & $0.291$ & $1.676$ & $0.891$ \\
 & HyperST & $0.568{\pm}0.01$ & $0.256{\pm}0.02$ & $0.398{\pm}0.03$ & $0.380{\pm}0.02$ & $0.661{\pm}0.01$ & $0.453$ & $1.254$ & $0.798$ \\
 & TRIPLEX & $0.568{\pm}0.01$ & $0.218{\pm}0.02$ & $0.408{\pm}0.04$ & $0.382{\pm}0.01$ & $0.662{\pm}0.01$ & $0.448$ & $1.241$ & $0.798$ \\
\rowcolor{oursrow} & \morph{} (ours) & \best{$0.582{\pm}0.01$} & \best{$0.271{\pm}0.01$} & \best{$0.427{\pm}0.03$} & \best{$0.404{\pm}0.00$} & \best{$0.700{\pm}0.01$} & \best{$0.477$} & \best{$1.188$} & \best{$0.770$} \\
\midrule
\multirow{7}{*}{\textbf{HVG-100}} & ST-Net & $0.611{\pm}0.01$ & $0.221{\pm}0.01$ & $0.355{\pm}0.04$ & $0.327{\pm}0.01$ & $0.696{\pm}0.01$ & $0.442$ & $3.108$ & $1.283$ \\
 & Hist2ST & $0.473{\pm}0.07$ & $0.274{\pm}0.03$ & $0.222{\pm}0.04$ & $0.341{\pm}0.03$ & $0.446{\pm}0.12$ & $0.351$ & $1.853$ & $1.004$ \\
 & BLEEP & $0.632{\pm}0.01$ & $0.247{\pm}0.02$ & $0.399{\pm}0.04$ & $0.377{\pm}0.02$ & $0.696{\pm}0.01$ & $0.470$ & $1.594$ & $0.920$ \\
 & STEM & $0.565{\pm}0.01$ & $0.192{\pm}0.00$ & $0.236{\pm}0.02$ & $0.240{\pm}0.03$ & $0.602{\pm}0.02$ & $0.367$ & $1.911$ & $1.000$ \\
 & HyperST & $0.671{\pm}0.01$ & $0.319{\pm}0.00$ & $0.404{\pm}0.02$ & \best{$0.436{\pm}0.01$} & $0.724{\pm}0.01$ & $0.511$ & $1.536$ & $0.921$ \\
 & TRIPLEX & $0.671{\pm}0.01$ & $0.303{\pm}0.01$ & $0.402{\pm}0.03$ & $0.430{\pm}0.01$ & $0.728{\pm}0.00$ & $0.507$ & $1.498$ & $0.904$ \\
\rowcolor{oursrow} & \morph{} (ours) & \best{$0.687{\pm}0.01$} & \best{$0.327{\pm}0.01$} & \best{$0.412{\pm}0.04$} & $0.432{\pm}0.01$ & \best{$0.765{\pm}0.01$} & \best{$0.525$} & \best{$1.459$} & \best{$0.890$} \\
\midrule
\multirow{7}{*}{\textbf{HVG-150}} & ST-Net & $0.615{\pm}0.01$ & $0.236{\pm}0.01$ & $0.240{\pm}0.03$ & $0.307{\pm}0.02$ & $0.704{\pm}0.00$ & $0.420$ & $2.782$ & $1.218$ \\
 & Hist2ST & $0.527{\pm}0.01$ & $0.253{\pm}0.02$ & $0.131{\pm}0.00$ & $0.376{\pm}0.02$ & $0.460{\pm}0.12$ & $0.349$ & $1.677$ & $0.950$ \\
 & BLEEP & $0.637{\pm}0.02$ & $0.266{\pm}0.01$ & $0.287{\pm}0.03$ & $0.376{\pm}0.01$ & $0.714{\pm}0.02$ & $0.456$ & $1.472$ & $0.877$ \\
 & STEM & $0.042{\pm}0.01$ & $0.197{\pm}0.01$ & $0.152{\pm}0.03$ & $0.248{\pm}0.02$ & $0.582{\pm}0.03$ & $0.244$ & $3.164$ & $1.260$ \\
 & HyperST & $0.690{\pm}0.01$ & $0.328{\pm}0.02$ & $0.272{\pm}0.02$ & $0.440{\pm}0.02$ & $0.744{\pm}0.00$ & $0.495$ & $1.414$ & $0.878$ \\
 & TRIPLEX & $0.684{\pm}0.01$ & $0.295{\pm}0.00$ & $0.282{\pm}0.02$ & $0.445{\pm}0.01$ & $0.744{\pm}0.00$ & $0.490$ & $1.428$ & $0.878$ \\
\rowcolor{oursrow} & \morph{} (ours) & \best{$0.702{\pm}0.01$} & \best{$0.334{\pm}0.00$} & \best{$0.290{\pm}0.03$} & \best{$0.447{\pm}0.01$} & \best{$0.769{\pm}0.01$} & \best{$0.508$} & \best{$1.382$} & \best{$0.861$} \\
\bottomrule
\end{tabular}%
}
\end{table*}

\section{Experimental Setup}
\label{sec:setup}
\noindent\textbf{Data and features.}\quad
We use five HEST-1k~\cite{jaume2024hest} cohorts: invasive ductal carcinoma (IDC, breast), clear cell renal cell carcinoma (CCRCC, kidney), pancreatic adenocarcinoma (PAAD, pancreas), prostate adenocarcinoma (PRAD, prostate) and skin cutaneous melanoma (SKCM, skin). Each cohort covers one organ. Together the five cohorts contain 56 slides and 197{,}413 spots, with two to six outer test folds per cohort (see detail in the \hyperref[app:start]{Appendix}). Each spot is represented by concatenated frozen UNI and CONCH embeddings.

\noindent\textbf{Gene panels.}\quad
By default we predict the 50 most highly variable genes (HVG); we write HVG-50 for this panel. We also report 100- and 150-gene HVG panels, and 50-gene panels of differentially expressed genes across Leiden clusters (DEG) or of highly variable genes with high mean expression (HMHVG). Panels are selected on training data only.

\noindent\textbf{Evaluation regimes.}\quad
In the within-organ regime, a model is trained and tested on slides of one cohort. In the leave-one-organ-out (LOOO) regime, one organ is held out and the model is trained on the other four. Organ identity is never an input. Splits are slide-disjoint. We use neither patient identifiers nor the patient-stratified splits of HEST-Benchmark, so the results measure slide-level generalization and are not directly comparable with published HEST-Benchmark values.

\noindent\textbf{Metrics.}\quad
The primary metric is the Pearson correlation coefficient (PCC), computed per gene and averaged over genes. We also report MSE and the mean absolute error (MAE). Checkpoints are selected on inner validation data, each outer test fold is evaluated once, and results are averaged over outer folds and three seeds.

\noindent\textbf{Baselines and implementation.}\quad
We compare with ST-Net~\cite{he2020stnet}, Hist2ST~\cite{zeng2022hist2st}, BLEEP~\cite{xie2023bleep}, STEM~\cite{zhu2025diffusion}, TRIPLEX~\cite{chung2024triplex} and HyperST~\cite{zhang2026hyperst}, all with matched features, panels, splits, training budgets and model selection. \morph{} uses hidden width 256 and four attention heads (see detail in the \hyperref[app:start]{Appendix}).

\section{Results}
\label{sec:results}

\subsection*{RQ1: How accurately does ADePT predict expression?}
\label{sec:rq1}
To answer \textbf{RQ1}, we compare \morph{} with six
state-of-the-art methods across different HVG
gene-panel sizes (see Table~\ref{tab:panel_strategy}).
 At 50 genes \morph{} reaches $0.477$ mean PCC, $0.024$ above the strongest baseline, HyperST ($0.453$). The margins at 100 and 150 genes are $0.014$ and $0.013$. \morph{} is the most accurate method in 14 of the 15 cohort--panel cells; the exception is PRAD at 100 genes, where HyperST is $0.004$ higher. \morph{} also has the lowest mean MSE and MAE on all three panels, so the gain in correlation is not accompanied by a higher absolute error.

\noindent The gain at 50 genes is significant in a paired test over cohort--seed runs, and the mean PCC is highest under both further selection strategies.
Over the 15 cohort--seed runs at 50 genes, \morph{} exceeds HyperST by $0.024$ mean PCC (95\% confidence interval $[0.015,0.033]$, Wilcoxon $p{=}2\times10^{-4}$) and exceeds TRIPLEX by $0.029$ ($[0.020,0.039]$, $p{=}6\times10^{-5}$). \morph{} is higher in 14 and 15 of the 15 runs, respectively (see detail in the \hyperref[app:start]{Appendix}). \morph{} also has the highest mean PCC under the DEG ($0.605$ against $0.601$) and HMHVG ($0.642$ against $0.631$) strategies, where its mean MSE and MAE are within $0.03$ of the best baseline (see detail in the \hyperref[app:start]{Appendix}).

\subsection*{RQ2: Does adaptive depth preserve accuracy with fewer updates?}
\label{sec:rq2}

% In \textbf{RQ2}, we compare \morph{} with a separately trained fixed-depth counterpart that applies the same block architecture $K{=}4$ times to every spot, with the same features and neighbors. Table~\ref{tab:ablation} lists the per-cohort PCC of separately trained fixed depths $K{=}1$ to $4$ and of \morph{} on the 50-gene panel.

% \noindent\textbf{Adaptive halting has the same mean PCC as fixed depth on the 50-gene panel, to three decimals, with 57\% fewer updates.}
% On the 50-gene panel both models have $0.477$ mean PCC at three decimals, and \morph{} executes $1.73$ updates per spot, a $56.7\%$ reduction (Fig.~\ref{fig:tradeoff}). The value $1.73$ is the macro-average of the five cohort mean depths; pooling the spots of all cohorts (see detail in the \hyperref[app:start]{Appendix}) gives a spot-weighted mean depth of $1.34$, a $66.5\%$ reduction. On the 100- and 150-gene panels the mean PCC, computed from unrounded cohort values, is $0.001$ and $0.005$ lower with $57.4\%$ and $59.6\%$ fewer updates. Adaptive depth raises PCC on CCRCC at all three panel sizes (by $0.012$ to $0.024$), and the largest decrease occurs on PAAD ($0.010$ to $0.018$). On the 50-gene panel, PAAD is also the cohort on which the router retains the most depth ($3.10$ updates per spot). PAAD has three slides and a seed-level SD of about $0.03$.

\begin{figure}[!ht]
\centering
\includegraphics[width=\linewidth]{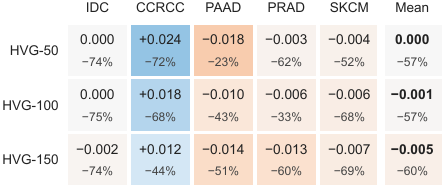}
\caption{\textbf{Adaptive minus fixed-depth ($K{=}4$) PCC} per cohort and panel, with the change in executed updates below each value (see detail in the \hyperref[app:start]{Appendix}).}
\label{fig:tradeoff}
\end{figure}

\noindent\textbf{Adaptive depth preserves comparable
accuracy with fewer updates.}
On the 50-gene panel, \morph{} and fixed depth
($K=4$) achieve the same mean PCC ($0.477$),
while \morph{} reduces updates per spot by
$56.7\%$ (from $4$ to $1.73$; Fig.~\ref{fig:tradeoff}).
The spot-weighted mean depth is $1.34$, corresponding
to a $66.5\%$ reduction
(see detail in the \hyperref[app:start]{Appendix}).
On the 100- and 150-gene panels, PCC differs
by only $0.001$ and $0.005$, respectively,
despite reducing updates by $57.4\%$ and
$59.6\%$. Across individual cohorts, the differences are small relative to the variation across seeds, except on CCRCC, where adaptive depth is clearly higher ($+0.024$ and $+0.018$ PCC on the 50- and 100-gene panels). Overall, these results
show that adaptive depth substantially reduces
computation while maintaining comparable
prediction accuracy.

% \noindent\textbf{The router assigns different depths within and between cohorts.}
% Fig.~\ref{fig:depth_dist} shows the executed depth of every test spot. Almost all IDC and CCRCC spots halt after one update. PRAD spots are distributed mainly over depths one to three, and SKCM spots are distributed over depths one to four. PAAD is bimodal: $30\%$ of its spots halt at depth one and $70\%$ run to depth four. The mean depth of a cohort (for example, $1.51$ on PRAD) does not show this distribution. Part of the variation is between seeds. In seed 1 of CCRCC and in seed 2 of PRAD, every test spot halts after one update (see detail in the \hyperref[app:start]{Appendix}), so these two models run as a fixed depth of one. We have not tested whether the spots that run deeper benefit from the additional updates, and we have not identified what separates the two groups of PAAD spots.

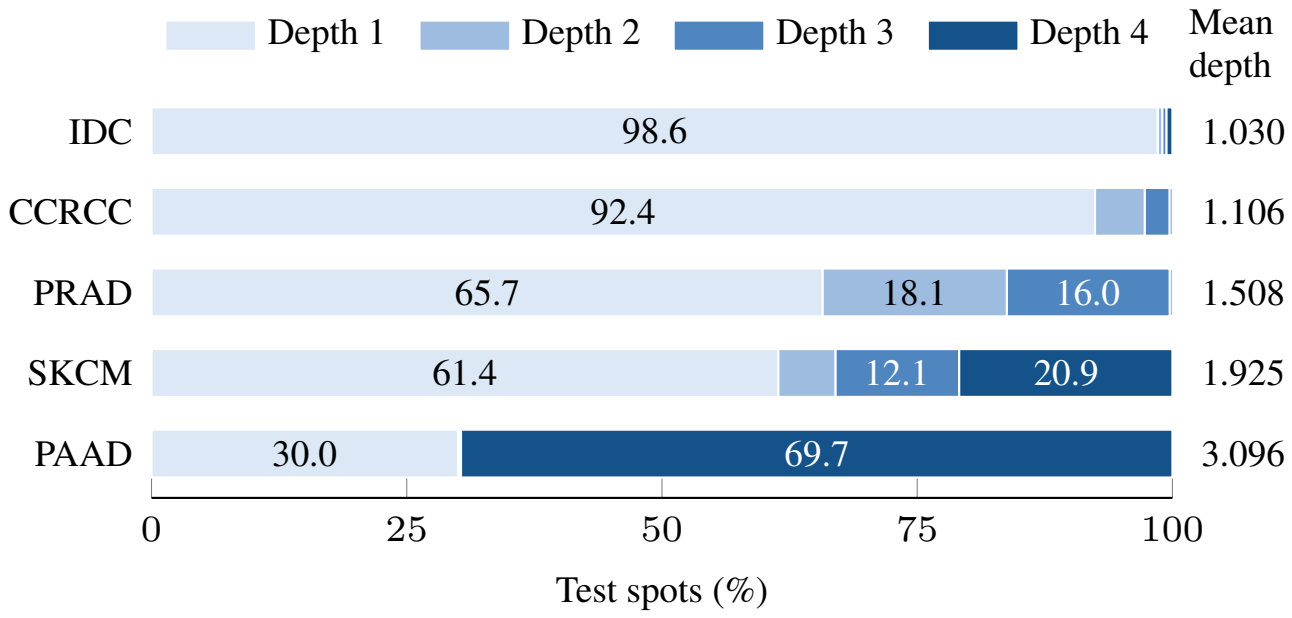
\begin{figure}[!ht]
\centering
% Redrawn from Appendix Table~\ref{tab:depth_table1} (was figures/tirtho_depth_distribution.pdf)
% \includegraphics[width=\linewidth]{figures/tirtho_depth_distribution.pdf}
\begin{tikzpicture}
\begin{axis}[
    width=\linewidth, height=4.3cm,
    xbar stacked, bar width=9pt,
    xmin=0, xmax=100, ymin=0.45, ymax=5.55,
    ytick={1,2,3,4,5}, yticklabels={PAAD,SKCM,PRAD,CCRCC,IDC},
    xtick={0,25,50,75,100}, xlabel={Test spots (\%)},
    axis x line*=bottom, axis y line*=left, y axis line style={draw=none}, ytick style={draw=none},
    tick label style={font=\scriptsize}, label style={font=\scriptsize},
    area legend, legend columns=4,
    legend style={font=\scriptsize, draw=none, at={(0.5,1.03)}, anchor=south, /tikz/every even column/.append style={column sep=4pt}},
    clip=false,
]
\addplot[fill=depthone, draw=white] coordinates {(30.031,1) (61.382,2) (65.718,3) (92.414,4) (98.558,5)};
\addplot[fill=depthtwo, draw=white] coordinates {(0.053,1) (5.603,2) (18.057,3) (4.869,4) (0.441,5)};
\addplot[fill=depththree, draw=white] coordinates {(0.229,1) (12.118,2) (15.954,3) (2.429,4) (0.401,5)};
\addplot[fill=depthfour, draw=white] coordinates {(69.687,1) (20.897,2) (0.271,3) (0.288,4) (0.599,5)};
\legend{Depth 1, Depth 2, Depth 3, Depth 4}
\coordinate (dl1) at (axis cs:49.3,5);
\coordinate (dl2) at (axis cs:46.2,4);
\coordinate (dl3) at (axis cs:32.9,3);
\coordinate (dl4) at (axis cs:74.7,3);
\coordinate (dl5) at (axis cs:91.7,3);
\coordinate (dl6) at (axis cs:30.7,2);
\coordinate (dl7) at (axis cs:73,2);
\coordinate (dl8) at (axis cs:89.6,2);
\coordinate (dl9) at (axis cs:15,1);
\coordinate (dl10) at (axis cs:65.2,1);
\node[font=\scriptsize, anchor=west] at (axis cs:101,5) {1.030};
\node[font=\scriptsize, anchor=west] at (axis cs:101,4) {1.106};
\node[font=\scriptsize, anchor=west] at (axis cs:101,3) {1.508};
\node[font=\scriptsize, anchor=west] at (axis cs:101,2) {1.925};
\node[font=\scriptsize, anchor=west] at (axis cs:101,1) {3.096};
\node[font=\scriptsize, anchor=south west, align=left, inner sep=1pt] at (axis cs:101,5.5) {Mean\\depth};
\end{axis}
\node[font=\scriptsize] at (dl1) {98.6};
\node[font=\scriptsize] at (dl2) {92.4};
\node[font=\scriptsize] at (dl3) {65.7};
\node[font=\scriptsize] at (dl4) {18.1};
\node[font=\scriptsize,text=white] at (dl5) {16.0};
\node[font=\scriptsize] at (dl6) {61.4};
\node[font=\scriptsize,text=white] at (dl7) {12.1};
\node[font=\scriptsize,text=white] at (dl8) {20.9};
\node[font=\scriptsize] at (dl9) {30.0};
\node[font=\scriptsize,text=white] at (dl10) {69.7};
\end{tikzpicture}
\caption{\textbf{Executed depth} (50-gene HVG panel). Each test spot is counted once per seed, and numbers in the bars are percentages (see detail in the \hyperref[app:start]{Appendix}).}
\label{fig:depth_dist}
\end{figure}

\noindent\textbf{Adaptive depth varies across cohorts.}
Fig.~\ref{fig:depth_dist} shows how \morph{} allocates
refinement depth across five cohorts. Most IDC and
CCRCC spots stop after one update, while PRAD and SKCM show more varied depth distributions. PAAD shows two
main groups, with $30\%$ of spots stopping at depth one
and $70\%$ continuing to depth four. These results
show that the learned router allocates different
amounts of computation across cohorts and spots.
Depth allocation also varies across seeds
(see detail in the \hyperref[app:start]{Appendix}).

\begin{figure}[t]
\centering
\includegraphics[width=\linewidth]{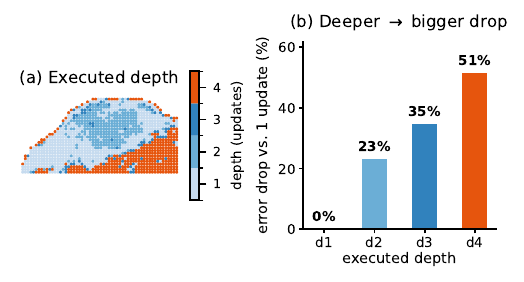}
\caption{\textbf{Per-spot depth and its benefit on SKCM slide TENX117} (50-gene HVG panel). (a) Each spot is colored by its executed depth. (b) Reduction in mean per-spot MSE at the executed depth relative to halting at depth one, per executed-depth group (group sizes: see detail in the \hyperref[app:start]{Appendix}). Depth-one spots are the halt reference ($0\%$); spots the router runs deeper gain more, and the gain grows with depth.}
\label{fig:depth_benefit}
\end{figure}

\noindent\textbf{An Example: how the adaptive depth works, on one slide.}\quad
Figure~\ref{fig:depth_benefit} shows a single tissue slide (SKCM TENX117). The router gives each spot its own number of steps, its executed depth. In (a), the light spots stop after one step, while the darker and orange spots are given more, up to four; the choice is not random, as calm inner areas stop early and busy edges get more steps. Does the extra work pay off? In (b), for the spots the router runs deeper, we compare the MSE after just one step with the MSE at their executed depth. The deeper a spot goes, the more its MSE drops, by about half for the deepest spots. In short, the router works harder only on the spots where it helps (see detail in the \hyperref[app:start]{Appendix}).

% \begin{table*}[t]
% \centering
% \caption{\textbf{Depth-policy ablation on the 50-gene HVG panel.} All variants use the same shared block. PCC is the mean $\pm$ SD over three seeds. The best value per column at three decimals is in \best{bold} (ties included), and the \morph{} row is shaded.}
% \label{tab:ablation}
% \setlength{\tabcolsep}{5pt}
% \renewcommand{\arraystretch}{1.0}
% \resizebox{\textwidth}{!}{%
% \begin{tabular}{lccccc}
% \toprule
% Variant & IDC & CCRCC & PAAD & PRAD & SKCM  \\
% \midrule
% \grp{Depth policy (same shared block)} \\
% \quad Fixed depth $K{=}1$ & $0.581{\pm}0.008$ & $0.263{\pm}0.006$ & $0.426{\pm}0.031$ & $0.394{\pm}0.004$ & $0.700{\pm}0.002$  \\
% \quad Fixed depth $K{=}2$ & \best{$0.586{\pm}0.006$} & $0.245{\pm}0.003$ & $0.429{\pm}0.033$ & \best{$0.407{\pm}0.007$} & $0.698{\pm}0.009$  \\
% \quad Fixed depth $K{=}3$ & $0.585{\pm}0.005$ & $0.243{\pm}0.021$ & $0.429{\pm}0.038$ & \best{$0.407{\pm}0.001$} & $0.702{\pm}0.007$  \\
% \quad Fixed depth $K{=}4$ & $0.582{\pm}0.003$ & $0.247{\pm}0.010$ & \best{$0.445{\pm}0.028$} & \best{$0.407{\pm}0.011$} & \best{$0.704{\pm}0.007$}  \\
% \midrule
% \rowcolor{oursrow} \morph{} (full; $1.73$ updates per spot) & $0.582{\pm}0.008$ & \best{$0.271{\pm}0.006$} & $0.427{\pm}0.031$ & $0.404{\pm}0.003$ & $0.700{\pm}0.009$  \\
% \bottomrule
% \end{tabular}%
% }
% \end{table*}

\begin{table*}[t]
\centering
\caption{\textbf{Depth-policy ablation on the 50-gene HVG panel.} All variants use the same shared block. PCC is the mean $\pm$ SD over three seeds. For \morph{}, the mean executed depth per test spot is given in parentheses. The two best values per column are in \best{bold} (ties included).}
\label{tab:ablation}
\setlength{\tabcolsep}{5pt}
\renewcommand{\arraystretch}{1.0}
\resizebox{\textwidth}{!}{%
\begin{tabular}{lccccc}
\toprule
Variant & IDC & CCRCC & PAAD & PRAD & SKCM  \\
\midrule
\multicolumn{6}{l}{\textit{Depth policy (same shared block)}} \\
\quad Fixed depth $K{=}1$ & $0.565{\pm}0.008$ & $0.225{\pm}0.006$ & $0.395{\pm}0.031$ & $0.375{\pm}0.004$ & $0.678{\pm}0.005$ \\
\quad Fixed depth $K{=}2$ & $0.581{\pm}0.006$ & $0.234{\pm}0.005$ & $0.415{\pm}0.033$ & $0.391{\pm}0.007$ & $0.690{\pm}0.009$ \\
\quad Fixed depth $K{=}3$ & $0.579{\pm}0.005$ & $0.241{\pm}0.012$ & \best{$0.432{\pm}0.038$} & $0.402{\pm}0.003$ & $0.699{\pm}0.007$ \\
\quad Fixed depth $K{=}4$ & \best{$0.582{\pm}0.003$} & \best{$0.247{\pm}0.010$} & \best{$0.445{\pm}0.028$} & \best{$0.407{\pm}0.011$} & \best{$0.704{\pm}0.007$} \\
\midrule
\rowcolor{oursrow} \morph{} (full; $1.73$ updates per spot) & \best{$0.582{\pm}0.008$} (1.03) & \best{$0.271{\pm}0.006$} (1.11) & $0.427{\pm}0.031$ (3.10) & \best{$0.404{\pm}0.003$} (1.51) & \best{$0.700{\pm}0.009$} (1.93) \\
\bottomrule
\end{tabular}%
}
\end{table*}

\subsection*{RQ3: Do fewer updates reduce measured cost?}
\label{sec:rq3}
We compare \morph{} with the fixed-depth model
($K=4$) to measure the computational savings
from adaptive refinement. Both models use the
same precomputed UNI and CONCH embeddings.
We report prediction-model FLOPs and inference
latency on an NVIDIA A100 GPU.

\begin{figure}[!ht]
\centering
% Redrawn from Tables 2, 16 and 18 (was figures/tirtho_efficiency.pdf)
\begin{tikzpicture}
\pgfplotsset{effax/.style={
    width=4.3cm, height=4.0cm, scale only axis=false,
    tick label style={font=\scriptsize}, label style={font=\scriptsize},
    title style={font=\scriptsize, yshift=-3pt},
    axis x line*=bottom, axis y line*=left,
    ymajorgrids, grid style={gray!20}, clip=false}}
\begin{axis}[effax,
    title={(a) CCRCC, fixed depth $K$},
    xlabel={GFLOPs per slide}, ylabel={PCC},
    xmin=4, xmax=25, ymin=0.215, ymax=0.28,
    ytick={0.22,0.24,0.26,0.28},
    yticklabel style={/pgf/number format/fixed, /pgf/number format/precision=2}]
\addplot[gray!70, line width=0.9pt, mark=o, mark size=1.8pt, mark options={fill=white}]
    coordinates {(7.4,0.225) (12.3,0.234) (22.1,0.247)};
\node[font=\tiny, gray!80!black, anchor=south east] at (axis cs:7.1,0.2255) {$K{=}1$};
\node[font=\tiny, gray!80!black, anchor=north] at (axis cs:12.3,0.2325) {$K{=}2$};
\node[font=\tiny, gray!80!black, anchor=south] at (axis cs:22.1,0.2485) {$K{=}4$};
\addplot[only marks, mark=star, mark size=3.2pt, line width=0.9pt, color=green!55!black]
    coordinates {(8.7,0.271)};
\node[font=\scriptsize\bfseries, green!45!black, anchor=west] at (axis cs:9.6,0.271) {\morph{}};
\end{axis}
\begin{axis}[effax, xshift=4.05cm,
    title={(b) Speedup by slide size},
    xlabel={Spots per slide (thousands)}, ylabel={Latency speedup},
    xmin=0, xmax=10, ymin=0.7, ymax=2.4,
    ytick={1.0,1.5,2.0}, yticklabel={\pgfmathprintnumber[fixed,precision=1,fixed zerofill]{\tick}$\times$}]
\addplot[black!50, dashed, line width=0.6pt, forget plot] coordinates {(0,1) (10,1)};
\node[font=\tiny, black!60, anchor=north east] at (axis cs:10,0.99) {No speedup};
\addplot[only marks, mark=*, mark size=2pt, color=green!55!black]
    coordinates {(8.9,1.56) (3.1,2.22) (2.7,1.34) (2.5,1.09)};
\addplot[only marks, mark=*, mark size=2pt, color=orange!85!black]
    coordinates {(1.5,0.85)};
\node[font=\tiny, anchor=east] at (axis cs:8.7,1.56) {IDC};
\node[font=\tiny, anchor=west] at (axis cs:3.25,2.22) {CCRCC};
\node[font=\tiny, anchor=west] at (axis cs:2.85,1.34) {PRAD};
\node[font=\tiny, anchor=west] at (axis cs:2.65,1.09) {PAAD};
\node[font=\tiny, anchor=west] at (axis cs:1.65,0.85) {SKCM};
\end{axis}
\end{tikzpicture}
\caption{\textbf{Measured efficiency} (50-gene HVG panel, NVIDIA A100). (a) PCC against cost on CCRCC for \morph{}. (b) Latency of fixed depth $K{=}4$ divided by latency of \morph{}, per cohort, plotted against spots per slide.}
\label{fig:efficiency}
\end{figure}
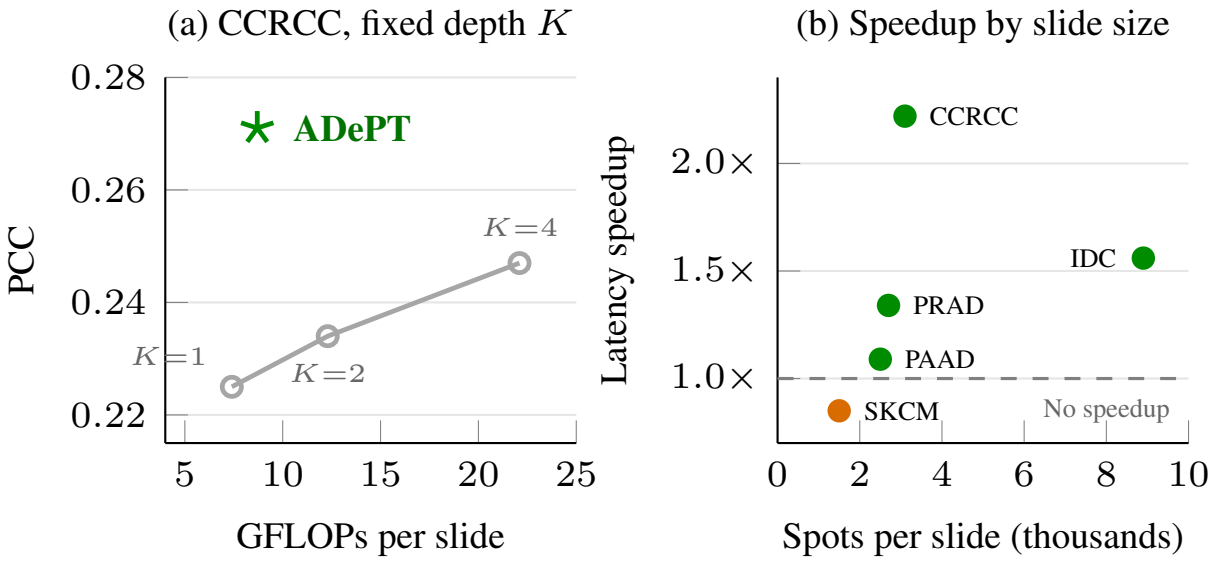

\noindent\textbf{Accuracy--computation trade-off.}\quad
Fig.~\ref{fig:efficiency}a compares prediction accuracy
and computational cost on CCRCC as a representative. \morph{} achieves
the highest PCC ($0.271$), compared with $0.225$--$0.247$
for fixed-depth models, while reducing computation
from $22.1$ to $8.7$ GFLOPs relative to fixed depth
($K=4$). Across all five cohorts, mean computational
cost decreases from $26.8$ to $13.8$ GFLOPs per slide.
% For example, IDC decreases from $63.5$ to $26.6$
% GFLOPs, with $74.7\%$ fewer updates. These results
% show that adaptive refinement maintains competitive
% accuracy while substantially reducing computational cost
(see detail in the \hyperref[app:start]{Appendix}).

\noindent\textbf{Latency improves on four of five cohorts.}\quad
Mean inference latency decreases from $7.0$ to
$5.1$\,ms per slide, with speedups of $1.56\times$
on IDC and $2.22\times$ on CCRCC
(Fig.~\ref{fig:efficiency}b).
On SKCM, the smallest cohort, latency increases
slightly from $4.7$ to $5.5$\,ms despite fewer
updates, suggesting that routing overhead
outweighs computational savings on smaller slides.
Overall, adaptive depth reduces inference latency
on four of the five cohorts.

% \noindent\textbf{On CCRCC, \morph{} is more accurate than every fixed depth; on average, fixed depth $K{=}1$ is $0.029$ lower with fewer updates.}
% Fig.~\ref{fig:efficiency}a compares \morph{} with fixed depths on CCRCC. \morph{} reaches $0.271$ PCC, fixed depth $K{=}1$ reaches $0.225$, and deeper fixed models reach $0.234$ to $0.247$ (Table~\ref{tab:ablation}). In the benchmarked seed, \morph{} halts every CCRCC spot after one update and costs $8.7$ GFLOPs per slide, against $7.4$ for $K{=}1$; the difference is the cost of the router. Because $92\%$ of CCRCC spots halt after one update, the gain on this cohort cannot be attributed to per-spot allocation alone: \morph{} is also trained differently, with soft exits over four updates. Over the five cohorts, fixed depth $K{=}1$ reaches $0.448$ mean PCC with one update per spot, against $0.477$ with $1.73$ updates for \morph{}.

\subsection*{RQ4: Which components contribute?}
\label{sec:ablation}

We ablate four components of \morph{} (update block, loss, spatial neighborhood,  foundation encoder) on IDC as a representative. We then evaluate encoder and neighbor sensitivity, the depth policy and the halting router on all five cohorts.

\begin{table}[t]
\centering\small
\caption{\textbf{Ablation of the model architecture} (IDC, HVG-50).}
\label{tab:abl_arch}
\setlength{\tabcolsep}{6pt}
\begin{tabular}{lc}
\toprule
Update block & PCC $\uparrow$ \\
\midrule
Slide only (no local attention) & $0.575{\pm}0.008$ \\
Local only (no slide token) & $0.576{\pm}0.006$ \\
Self-attention instead of slide token & $0.581{\pm}0.008$ \\
Self-attention instead of local attention & $0.576{\pm}0.008$ \\
\midrule
Local + slide, shared (\morph{}) & \best{$0.582{\pm}0.008$} \\
\bottomrule
\end{tabular}
\end{table}

\begin{table}[t]
\centering\small
\caption{\textbf{Ablation of the loss function} (IDC, HVG-50).}
\label{tab:abl_loss}
\setlength{\tabcolsep}{8pt}
\begin{tabular}{ccc}
\toprule
$\mathcal{L}_{\text{mse}}$ & $\mathcal{L}_{\text{pcc}}$ & PCC $\uparrow$ \\
\midrule
\checkmark & $\times$ & $0.577{\pm}0.005$ \\
$\times$ & \checkmark & $0.577{\pm}0.010$ \\
\checkmark & \checkmark & \best{$0.582{\pm}0.008$} \\
\bottomrule
\end{tabular}
\end{table}

\begin{table}[t]
\centering\small
\caption{\textbf{Ablation of the spatial neighborhood} (IDC, HVG-50).}
\label{tab:abl_nbr}
\setlength{\tabcolsep}{8pt}
\begin{tabular}{lc}
\toprule
Neighborhood & PCC $\uparrow$ \\
\midrule
No neighbors (slide only) & $0.575{\pm}0.008$ \\
Random neighbors & $0.572{\pm}0.008$ \\
Spatial $k$NN (full) & \best{$0.582{\pm}0.008$} \\
\bottomrule
\end{tabular}
\end{table}

\noindent\textbf{Model architecture.}\quad
In (Table~\ref{tab:abl_arch}), the full local+slide block gives the highest PCC ($0.582$). Removing local attention or the slide token lowers PCC to $0.575$ and $0.576$, and replacing local attention with all-to-all self-attention also gives $0.576$. Replacing the pooled slide token with self-attention gives a similar PCC ($0.581$) but makes the attention cost quadratic in the number of spots; we therefore keep the slide token, whose cost is linear. (more dataset in the \hyperref[app:start]{Appendix})

\noindent\textbf{Loss function.}\quad
We compare training with $\mathcal{L}_{\text{mse}}$ only, $\mathcal{L}_{\text{pcc}}$ only, and their combination (Table~\ref{tab:abl_loss}). Each term alone gives $0.577$ PCC, while the combination reaches $0.582$, suggesting that the error and correlation terms are complementary.

\noindent\textbf{Spatial neighborhood.}\quad
Using spatial $k$NN neighbors gives $0.582$ PCC (Table~\ref{tab:abl_nbr}). Removing the neighbors lowers PCC to $0.575$, and replacing them with random spots lowers it further to $0.572$, suggesting that the gain comes from spatially adjacent spots rather than from additional context alone.

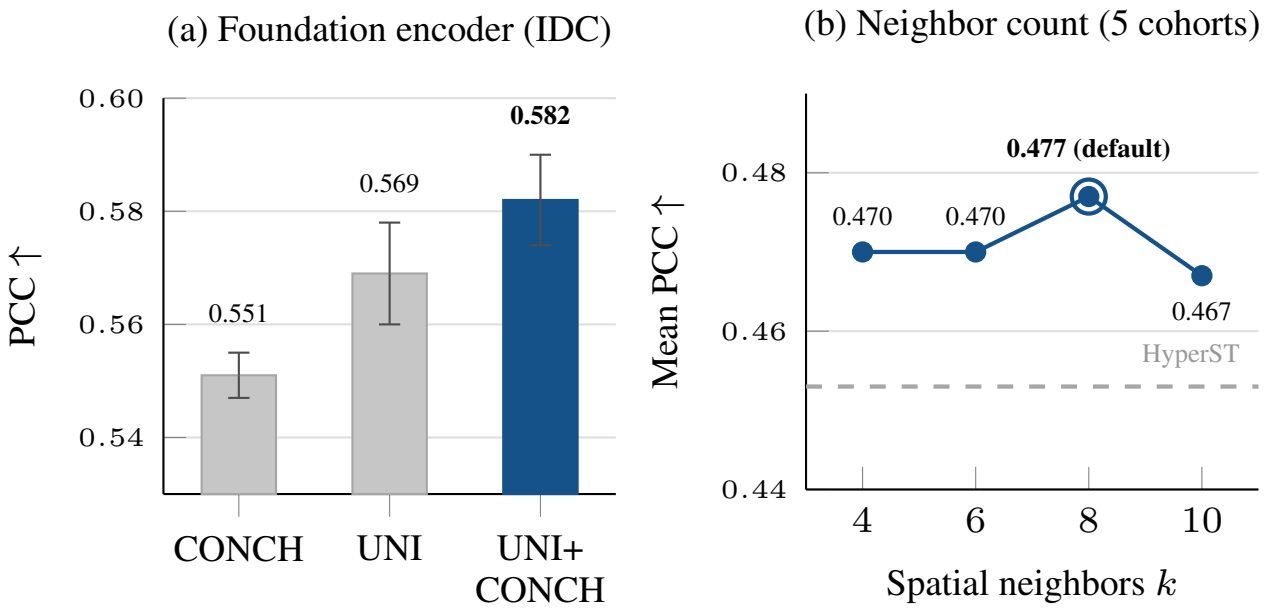
\begin{figure}[!ht]
\centering
% previous version: \includegraphics[width=\linewidth]{figures/tirtho_sensitivity.pdf}
\begin{minipage}[b]{0.49\linewidth}
\centering
\begin{tikzpicture}
\begin{axis}[
    width=1.12\linewidth, height=4.2cm,
    title={(a) Foundation encoder (IDC)}, title style={font=\scriptsize},
    ybar, bar width=14pt, bar shift=0pt,
    ymin=0.53, ymax=0.60,
    ylabel={PCC $\uparrow$}, ylabel style={font=\scriptsize},
    symbolic x coords={CONCH,UNI,UNIC},
    xtick={CONCH,UNI,UNIC}, xticklabels={CONCH,UNI,{UNI+\\CONCH}},
    ytick={0.54,0.56,0.58,0.60},
    xticklabel style={font=\scriptsize, align=center},
    yticklabel style={font=\tiny, /pgf/number format/fixed, /pgf/number format/fixed zerofill, /pgf/number format/precision=2},
    ymajorgrids, grid style={gray!25},
    axis x line*=bottom, axis y line*=left,
    enlarge x limits=0.25,
    error bars/y dir=both, error bars/y explicit,
    error bars/error bar style={black!70},
    clip=false,
]
\addplot[fill=gray!45, draw=gray!70] coordinates {
    (CONCH,0.551) +- (0,0.004)
    (UNI,0.569) +- (0,0.009)
};
\addplot[fill=ideablue, draw=ideablue] coordinates {
    (UNIC,0.582) +- (0,0.008)
};
\node[font=\tiny, anchor=south] at (axis cs:CONCH,0.557) {0.551};
\node[font=\tiny, anchor=south] at (axis cs:UNI,0.580) {0.569};
\node[font=\tiny\bfseries, anchor=south] at (axis cs:UNIC,0.592) {0.582};
\end{axis}
\end{tikzpicture}
\end{minipage}\hfill
\begin{minipage}[b]{0.49\linewidth}
\centering
\begin{tikzpicture}
\begin{axis}[
    width=1.12\linewidth, height=4.2cm,
    title={(b) Neighbor count (5 cohorts)}, title style={font=\scriptsize},
    xmin=3, xmax=11, ymin=0.44, ymax=0.49,
    xtick={4,6,8,10},
    xlabel={Spatial neighbors $k$}, xlabel style={font=\scriptsize},
    ylabel={Mean PCC $\uparrow$}, ylabel style={font=\scriptsize},
    xticklabel style={font=\scriptsize},
    yticklabel style={font=\tiny, /pgf/number format/fixed, /pgf/number format/fixed zerofill, /pgf/number format/precision=2},
    ymajorgrids, grid style={gray!25},
    axis x line*=bottom, axis y line*=left,
    clip=false,
]
\addplot[ideablue, thick, mark=*, mark size=1.6pt] coordinates {(4,0.470) (6,0.470) (8,0.477) (10,0.467)};
\addplot[only marks, mark=o, mark size=3.2pt, ideablue, thick] coordinates {(8,0.477)};
\addplot[gray!70, dashed, thick, domain=3:11] {0.453};
\node[font=\tiny, anchor=south] at (axis cs:4,0.471) {0.470};
\node[font=\tiny, anchor=south] at (axis cs:6,0.471) {0.470};
\node[font=\tiny\bfseries, anchor=south] at (axis cs:8,0.479) {0.477 (default)};
\node[font=\tiny, anchor=north] at (axis cs:10,0.466) {0.467};
\node[font=\tiny, text=gray!80, anchor=south east] at (axis cs:11,0.453) {HyperST};
\end{axis}
\end{tikzpicture}
\end{minipage}
\caption{\textbf{Sensitivity} (50-gene HVG panel). (a) \morph{} on IDC with three frozen encoders, ordered by feature dimension (512, 1024 and 1536). Bars are mean PCC over three seeds and error bars are $\pm$ SD. (b) Five-cohort mean PCC of \morph{} for four neighbor counts. The dashed line is HyperST, the strongest baseline.}
\label{fig:sensitivity}
\end{figure}

\noindent\textbf{Foundation encoder.}\quad
We compare CONCH, UNI, and their concatenation as input features (Fig.~\ref{fig:sensitivity}a). UNI+CONCH gives the best PCC ($0.582$, vs.\ $0.569$ for UNI and $0.551$ for CONCH), consistent with the five-cohort averages ($0.477$, $0.463$, and $0.445$; see detail in the \hyperref[app:start]{Appendix}). This suggests that the two encoders provide complementary morphological features.

\noindent\textbf{Encoder and neighbor sensitivity.}\quad
Among the five methods that were run with all three encoder configurations (ST-Net, Hist2ST, BLEEP, STEM and \morph{}), \morph{} has the highest mean PCC in each configuration (see detail in the \hyperref[app:start]{Appendix}). Varying the number of spatial neighbors, \morph{} reaches $0.470$, $0.470$, $0.477$ and $0.467$ five-cohort mean PCC for $k{=}4$, $6$, $8$ and $10$, and every value is above HyperST, the strongest baseline (Fig.~\ref{fig:sensitivity}b; see detail in the \hyperref[app:start]{Appendix}).

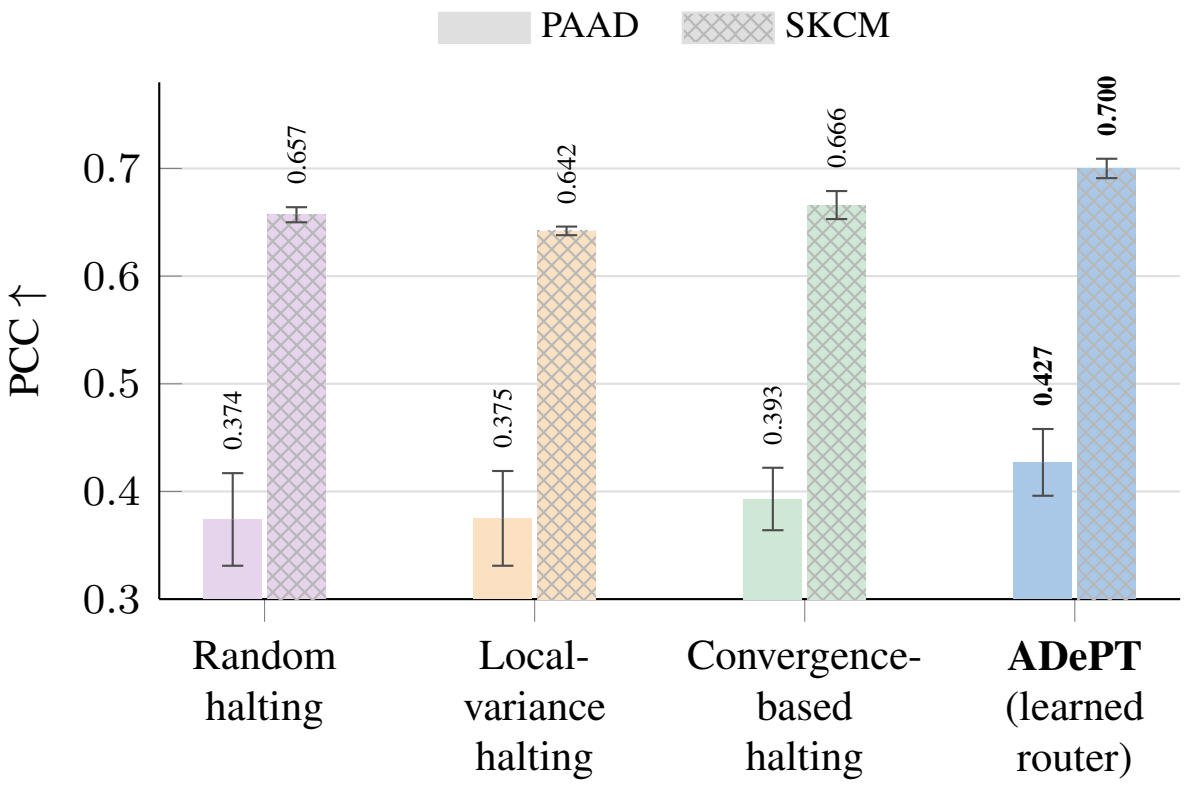
\begin{figure}[!ht]
\centering
\definecolor{haltA}{HTML}{E6D3EC}
\definecolor{haltB}{HTML}{FBE1C2}
\definecolor{haltC}{HTML}{CFE8D5}
\definecolor{haltD}{HTML}{A9C8E8}
\begin{tikzpicture}
\begin{axis}[
    width=\linewidth, height=5.0cm,
    ybar, bar width=11pt,
    ymin=0.30, ymax=0.78,
    ytick={0.3,0.4,0.5,0.6,0.7},
    ylabel={PCC $\uparrow$},
    symbolic x coords={Random,Local-variance,Convergence,ADePT},
    xtick={Random,Local-variance,Convergence,ADePT},
    xticklabels={{Random\\halting},{Local-\\variance\\halting},{Convergence-\\based\\halting},{\textbf{\morph{}}\\(learned\\router)}},
    xticklabel style={font=\footnotesize, align=center},
    yticklabel style={font=\footnotesize, /pgf/number format/fixed, /pgf/number format/fixed zerofill, /pgf/number format/precision=1},
    ylabel style={font=\footnotesize},
    ymajorgrids, grid style={gray!25},
    axis x line*=bottom, axis y line*=left,
    enlarge x limits=0.13,
    error bars/y dir=both, error bars/y explicit,
    error bars/error bar style={black!70},
    legend style={font=\scriptsize, draw=none, fill=none, at={(0.5,1.03)}, anchor=south, legend columns=2, /tikz/every even column/.append style={column sep=6pt}},
    clip=false,
]
\addlegendimage{area legend, fill=gray!25, draw=gray!25}
\addlegendentry{PAAD}
\addlegendimage{area legend, fill=gray!25, draw=gray!25, postaction={pattern=crosshatch, pattern color=black!28}}
\addlegendentry{SKCM}
% PAAD (solid)
\addplot[fill=haltA, draw=none, bar shift=-6pt, forget plot] coordinates {(Random,0.374) +- (0,0.043)};
\addplot[fill=haltB, draw=none, bar shift=-6pt, forget plot] coordinates {(Local-variance,0.375) +- (0,0.044)};
\addplot[fill=haltC, draw=none, bar shift=-6pt, forget plot] coordinates {(Convergence,0.393) +- (0,0.029)};
\addplot[fill=haltD, draw=none, bar shift=-6pt, forget plot] coordinates {(ADePT,0.427) +- (0,0.031)};
% SKCM (cross-hatched)
\addplot[fill=haltA, draw=none, bar shift=6pt, forget plot, postaction={pattern=crosshatch, pattern color=black!28}] coordinates {(Random,0.657) +- (0,0.007)};
\addplot[fill=haltB, draw=none, bar shift=6pt, forget plot, postaction={pattern=crosshatch, pattern color=black!28}] coordinates {(Local-variance,0.642) +- (0,0.004)};
\addplot[fill=haltC, draw=none, bar shift=6pt, forget plot, postaction={pattern=crosshatch, pattern color=black!28}] coordinates {(Convergence,0.666) +- (0,0.013)};
\addplot[fill=haltD, draw=none, bar shift=6pt, forget plot, postaction={pattern=crosshatch, pattern color=black!28}] coordinates {(ADePT,0.700) +- (0,0.009)};
% value labels
\node[font=\tiny, rotate=90, anchor=west] at ([xshift=-6pt]axis cs:Random,0.421) {0.374};
\node[font=\tiny, rotate=90, anchor=west] at ([xshift=-6pt]axis cs:Local-variance,0.423) {0.375};
\node[font=\tiny, rotate=90, anchor=west] at ([xshift=-6pt]axis cs:Convergence,0.426) {0.393};
\node[font=\tiny\bfseries, rotate=90, anchor=west] at ([xshift=-6pt]axis cs:ADePT,0.462) {0.427};
\node[font=\tiny, rotate=90, anchor=west] at ([xshift=6pt]axis cs:Random,0.668) {0.657};
\node[font=\tiny, rotate=90, anchor=west] at ([xshift=6pt]axis cs:Local-variance,0.650) {0.642};
\node[font=\tiny, rotate=90, anchor=west] at ([xshift=6pt]axis cs:Convergence,0.683) {0.666};
\node[font=\tiny\bfseries, rotate=90, anchor=west] at ([xshift=6pt]axis cs:ADePT,0.713) {0.700};
\end{axis}
\end{tikzpicture}
\caption{\textbf{Halting policy ablation} (50-gene HVG panel, hard halting at inference). Solid bars are PAAD and cross-hatched bars are SKCM.}
\label{fig:router_paad}
\end{figure}

\noindent\textbf{Depth policy.}\quad
Table~\ref{tab:ablation} compares \morph{} with
fixed-depth models ($K=1$--$4$). Mean PCC increases
from $0.448$ at $K=1$ to $0.477$ at $K=4$.
\morph{} achieves the same PCC ($0.477$) using
only $1.73$ updates per spot instead of $4$.
It also outperforms all fixed-depth models on CCRCC
($0.271$ vs.\ at most $0.247$), while maintaining
comparable accuracy on the other cohorts.

\begin{figure*}[t]
\centering
\includegraphics[width=\textwidth]{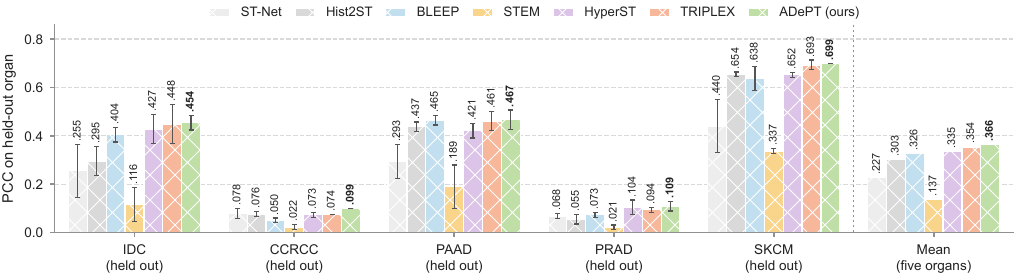}
\caption{\textbf{Cross-organ transfer.} Leave-one-organ-out PCC on the 50-gene HVG panel. Bars are means over three seeds and whiskers are $\pm$ SD.}
\label{fig:looo}
\end{figure*}

\noindent\textbf{Halting router.}\quad
We compare the learned router with three stopping
rules: convergence~\cite{zhou2020pabee},
local feature variance~\cite{figurnov2017sact},
and random halting~\cite{huang2016stochastic}.
The learned router achieves the highest mean PCC
($0.477$), compared with $0.462$, $0.452$, and
$0.454$ for the three rules
(see detail in the \hyperref[app:start]{Appendix}).
The largest improvements occur on PAAD and SKCM,
where the router outperforms the alternative rules
by $0.034$--$0.058$ PCC
(Fig.~\ref{fig:router_paad}).

\subsection*{RQ5: Does ADePT transfer to unseen organs?}
\label{sec:transfer}

We evaluate \morph{} on five unseen organs using
leave-one-organ-out (LOOO) evaluation. All methods
use the same frozen features, 50-gene HVG panel,
and three seeds. As shown in Fig.~\ref{fig:looo},
\morph{} achieves the highest mean PCC ($0.366$),
compared with TRIPLEX ($0.354$), HyperST ($0.335$),
and BLEEP ($0.326$). The improvements over
HyperST ($p=0.003$) and BLEEP ($p=0.001$) are
statistically significant, while the difference
from TRIPLEX ($p=0.33$) is not. Although
prediction accuracy remains low for CCRCC and
PRAD (PCC below $0.11$), \morph{} shows
competitive performance across unseen organs
(see \hyperref[app:start]{Appendix} for details).

\begin{figure*}[t]
\centering
\includegraphics[width=\textwidth]{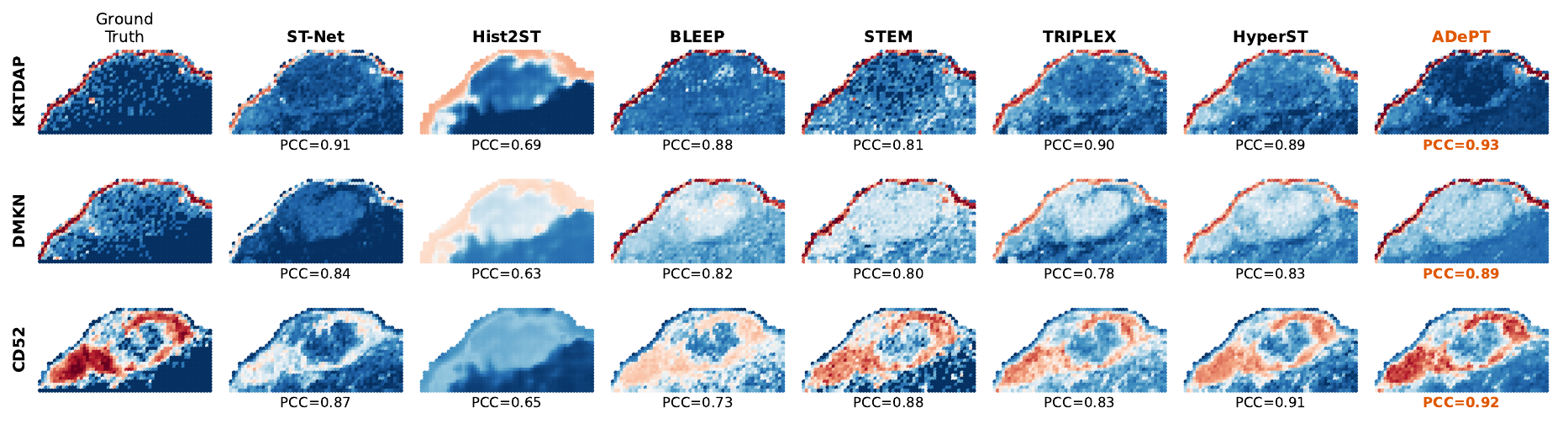}
\caption{\textbf{Qualitative spatial expression maps on the held-out SKCM slide TENX117} (50-gene HVG panel).}
\label{fig:qualitative}
\end{figure*}

\noindent\textbf{Spatial gene-expression patterns.}\quad
To examine whether \morph{} can preserve spatial
gene-expression patterns, we compare its predictions
with ground-truth expression maps on a held-out SKCM
slide (TENX117). Fig.~\ref{fig:qualitative} shows
three marker genes: KRTDAP, DMKN, and CD52.
\morph{} closely reproduces their spatial patterns
and achieves the highest per-gene PCC among all
methods ($0.93$, $0.89$, and $0.92$, respectively).
In contrast, the baselines tend to
oversmooth the patterns or miss high-expression
regions. These results show that \morph{} can
capture spatial differences in gene expression
across tissue regions.

\section{Limitations}
\label{sec:limitations}
Despite its accuracy and lower computation, \morph{} matches rather than exceeds the deepest fixed-depth model on average, and our evaluation relies on slide-level splits of five cohorts with frozen pathology encoders. A per-spot depth map on a real slide and an analysis of which spots benefit from the extra updates are given for a single slide in Fig.~\ref{fig:depth_benefit} and the \hyperref[app:start]{Appendix}. Future work includes patient-stratified evaluation, transcriptome-wide prediction and end-to-end image encoding.

\section{Conclusion}
In this work, we introduce \morph{}, an adaptive-depth model for predicting spatial gene expression from histology images. Our method applies one shared local--slide block repeatedly and uses a halting router to learn how many updates each spot receives. This approach lets most spots halt after one update while others continue to deeper refinement, which reduces computation without lowering accuracy. Extensive experiments on five HEST-1k cohorts demonstrate that \morph{} achieves the highest mean PCC among the compared methods across gene panels, selection strategies and held-out organs, and matches a four-step fixed-depth model with average $56.7\%$ fewer updates.

\subsection*{LLM Usage Statement}
We used a large language model (LLM) tool, ChatGPT (OpenAI), for (i)~language editing and revision of the manuscript text; (ii)~writing and refactoring plotting, results-aggregation and \LaTeX{} formatting scripts, including the figures drawn from the reported tables; and (iii)~consistency checks between the tables, figures and text. LLMs were not used to design the method, to generate or modify experimental data, to run training or evaluation, or to produce any reported numerical result. The authors reviewed all AI-assisted text and code and take full responsibility for the content.

{\small
\bibliographystyle{ieeenat_fullname}
\bibliography{references_tirtho}
}

\clearpage
\appendix
\phantomsection\label{app:start}
\etocdepthtag.toc{supp}
\begin{center}
{\LARGE\scshape Appendix}
\end{center}
\vspace{0.5em}

\section{Dataset}
\label{app:cohort_stats}

To evaluate \morph{}, we use five cohorts of the HEST-1k dataset~\cite{jaume2024hest}, a curated
collection of 10x Genomics Visium spatial transcriptomics samples paired with matched H\&E whole-slide
images (WSIs) and standardized metadata. Each cohort covers a distinct organ; per-cohort sample, spot, and
cross-validation-fold counts are summarized in Table~\ref{tab:cohort_stats}.
Spots are counted after barcode filtering; all cohorts use Visium spots with a 55\,\textmu m diameter.
For each spot we use the frozen spot-level UNI+CONCH image embedding provided at the HEST-bench
resolution, and the $\log(1+x)$-transformed expression over the selected gene panel as the prediction
target.

\begin{table}[H]
\centering
\caption{\textbf{HEST-1k cohort statistics.} Selected cohorts used in the reported experiments; spots are counted after barcode filtering and folds denote per-cohort train/test splits.}
\label{tab:cohort_stats}
\small
\begin{tabular}{l l r r r}
\toprule
Cohort & Organ & Samples & Spots & Folds \\
\midrule
IDC          & Breast      & 4 & 44{,}974 & 4 \\
CCRCC        & Kidney      & 24 & 74{,}220 & 6 \\
PAAD         & Pancreas    &  3 &  9{,}793 & 3 \\
PRAD         & Prostate    & 23 & 62{,}710 & 2 \\
SKCM         & Skin        &  2 &  5{,}716 & 2 \\
\bottomrule
\end{tabular}
\end{table}

\paragraph{Split granularity and patient disjointness.}
Each ``sample'' in Table~\ref{tab:cohort_stats} is a distinct HEST-1k slide (a whole-slide section),
and every fold is \emph{slide-disjoint}: no slide is shared between training and test. We do not use
patient or donor identifiers, and we do not use the patient-stratified splits of HEST-Benchmark, so for a cohort
in which one donor may contribute several slides we have not verified patient-level disjointness. The
within-organ numbers should therefore be read as \emph{slide-level} generalization and
could be optimistic if a cohort mixes multiple slides from the same patient. 

\section{Paired Statistical Tests}
\label{app:significance}
This section reports paired significance tests of \morph{} against all six baselines
(HyperST, TRIPLEX, BLEEP, ST-Net, Hist2ST, STEM) under the same splits and evaluation protocol. Tests are two-sided
Wilcoxon signed-rank tests over the $n{=}15$ cohort--seed HVG-50 PCC values (five cohorts $\times$ three seeds),
with 95\% bootstrap confidence intervals ($10^4$ resamples) on the mean paired gain.
\morph{} is significantly higher than every baseline (Table~\ref{tab:paired_tests}), and wins all $15$ cohort--seed pairs against all baselines except HyperST ($14/15$). The tests treat cohort--seed runs as units and do not model the dependence among seeds of one cohort, and they are not corrected for multiple comparisons.

\begin{table}[H]
\centering
\caption{\textbf{Paired tests on the 50-gene HVG panel} ($n{=}15$ cohort--seed pairs).}
\label{tab:paired_tests}
\small
\setlength{\tabcolsep}{4pt}
\resizebox{\columnwidth}{!}{%
\begin{tabular}{lcccc}
\toprule
Comparison & Mean gain & 95\% CI & $p$ (Wilcoxon) & Wins \\
\midrule
\morph{} vs.\ HyperST & $+0.024$ & $[+0.015,+0.033]$ & $2{\times}10^{-4}$ & 14/15 \\
\morph{} vs.\ TRIPLEX & $+0.029$ & $[+0.020,+0.039]$ & $6{\times}10^{-5}$ & 15/15 \\
\morph{} vs.\ BLEEP   & $+0.056$ & $[+0.042,+0.071]$ & $6{\times}10^{-5}$ & 15/15 \\
\morph{} vs.\ ST-Net  & $+0.071$ & $[+0.052,+0.092]$ & $6{\times}10^{-5}$ & 15/15 \\
\morph{} vs.\ Hist2ST & $+0.161$ & $[+0.117,+0.210]$ & $6{\times}10^{-5}$ & 15/15 \\
\morph{} vs.\ STEM    & $+0.186$ & $[+0.167,+0.206]$ & $6{\times}10^{-5}$ & 15/15 \\
\bottomrule
\end{tabular}%
}
\end{table}

\section{Gene-Selection Strategies (DEG and HMHVG)}
\label{app:panel_strategies}
In addition to the 50-gene HVG results in Table~\ref{tab:panel_strategy}, we report the two
alternative 50-gene selection strategies: DEG, selected by differential expression across Leiden
clusters, and HMHVG, highly variable genes with high mean expression. \morph{} attains the
highest five-cohort mean PCC under both strategies ($0.605$ for DEG and $0.642$ for HMHVG).

\begin{table*}[t]
\centering
\caption{\textbf{Within-organ performance across gene-selection strategies (50-gene DEG and HMHVG panels).} Per-cohort PCC is the mean $\pm$ SD over three seeds. Best per strategy in \best{bold}. The 50-gene HVG results are in Table~\ref{tab:panel_strategy}.}
\label{tab:panel_strategy_appendix}
\setlength{\tabcolsep}{3pt}
\renewcommand{\arraystretch}{1.0}
\resizebox{1.00\linewidth}{!}{%
\begin{tabular}{llrrrrr}
\toprule
Panel & Model & IDC & CCRCC & PAAD & PRAD & SKCM \\
\midrule
\multirow{7}{*}{\textbf{DEG}} & ST-Net & $0.697{\pm}0.01$ & $0.312{\pm}0.01$ & $0.425{\pm}0.03$ & $0.413{\pm}0.00$ & $0.752{\pm}0.01$ \\
 & Hist2ST & $0.549{\pm}0.07$ & $0.335{\pm}0.01$ & $0.352{\pm}0.01$ & $0.437{\pm}0.01$ & $0.656{\pm}0.00$ \\
 & BLEEP & $0.731{\pm}0.01$ & $0.304{\pm}0.00$ & $0.487{\pm}0.03$ & $0.466{\pm}0.00$ & $0.746{\pm}0.03$ \\
 & STEM & $0.684{\pm}0.02$ & $0.253{\pm}0.01$ & $0.306{\pm}0.04$ & $0.355{\pm}0.03$ & $0.617{\pm}0.02$ \\
 & HyperST & \best{$0.776{\pm}0.01$} & $0.398{\pm}0.01$ & $0.509{\pm}0.02$ & $0.535{\pm}0.02$ & $0.788{\pm}0.01$ \\
 & TRIPLEX & $0.768{\pm}0.02$ & $0.396{\pm}0.01$ & $0.509{\pm}0.02$ & $0.528{\pm}0.01$ & $0.786{\pm}0.01$ \\
 & \morph{} (ours) & $0.774{\pm}0.01$ & \best{$0.402{\pm}0.01$} & \best{$0.518{\pm}0.03$} & \best{$0.539{\pm}0.01$} & \best{$0.794{\pm}0.00$} \\
\midrule
\multirow{7}{*}{\textbf{HMHVG}} & ST-Net & $0.724{\pm}0.01$ & $0.339{\pm}0.01$ & $0.441{\pm}0.03$ & $0.452{\pm}0.00$ & $0.824{\pm}0.03$ \\
 & Hist2ST & $0.633{\pm}0.08$ & $0.387{\pm}0.01$ & $0.341{\pm}0.04$ & $0.477{\pm}0.01$ & $0.710{\pm}0.14$ \\
 & BLEEP & $0.739{\pm}0.02$ & $0.349{\pm}0.01$ & $0.493{\pm}0.02$ & $0.432{\pm}0.04$ & $0.849{\pm}0.02$ \\
 & STEM & $0.687{\pm}0.01$ & $0.290{\pm}0.01$ & $0.305{\pm}0.03$ & $0.337{\pm}0.02$ & $0.731{\pm}0.06$ \\
 & HyperST & \best{$0.775{\pm}0.01$} & $0.432{\pm}0.01$ & $0.500{\pm}0.03$ & $0.552{\pm}0.03$ & $0.897{\pm}0.00$ \\
 & TRIPLEX & $0.770{\pm}0.01$ & $0.429{\pm}0.01$ & $0.500{\pm}0.03$ & \best{$0.559{\pm}0.02$} & $0.892{\pm}0.00$ \\
 & \morph{} (ours) & $0.774{\pm}0.01$ & \best{$0.454{\pm}0.02$} & \best{$0.524{\pm}0.02$} & $0.555{\pm}0.02$ & \best{$0.901{\pm}0.00$} \\
\bottomrule
\end{tabular}%
}
\end{table*}

\section{Encoder Ablation}
\label{app:encoder}
We compare three encoder configurations on the within-organ HVG-50 PCC task, holding models, cohorts, gene panels, splits, and training budget fixed: UNI only (ViT-L/16, 1024-d), CONCH only (512-d), and the concatenated UNI+CONCH representation (1536-d) used in the main results (Table~\ref{tab:encoder}). For \morph{}, the five-cohort mean PCC is $0.445$ with CONCH, $0.463$ with UNI and $0.477$ with their concatenation, and \morph{} has the highest five-cohort mean under all three encoders.

\begin{table*}[t]
\centering\small
\caption{\textbf{Encoder ablation: within-organ HVG-50 PCC per encoder.} UNI-only (1024-d), CONCH-only (512-d), and concatenated UNI+CONCH (1536-d); mean $\pm$ SD over three seeds; average rows are five-cohort means; best per row in \best{bold}.}
\label{tab:encoder}
\setlength{\tabcolsep}{6pt}\renewcommand{\arraystretch}{1.0}
\begin{tabular}{ll ccccc}
\toprule
Encoder & Cohort & ST-Net & Hist2ST & BLEEP & STEM & \morph{} (ours) \\
\midrule
\multirow{6}{*}{\rotatebox[origin=c]{90}{\textbf{\shortstack{UNI\\(1024-d)}}}} & IDC~\tiny{Breast} & $0.538{\pm}0.008$ & $0.250{\pm}0.067$ & $0.508{\pm}0.005$ & $0.436{\pm}0.005$ & \best{$0.569{\pm}0.009$} \\
 & CCRCC~\tiny{Kidney} & $0.172{\pm}0.010$ & $0.214{\pm}0.015$ & $0.184{\pm}0.007$ & $0.116{\pm}0.002$ & \best{$0.264{\pm}0.010$} \\
 & PAAD~\tiny{Pancreas} & $0.353{\pm}0.022$ & $0.243{\pm}0.061$ & \best{$0.393{\pm}0.035$} & $0.227{\pm}0.017$ & $0.392{\pm}0.040$ \\
 & PRAD~\tiny{Prostate} & $0.251{\pm}0.008$ & $0.322{\pm}0.020$ & $0.343{\pm}0.009$ & $0.190{\pm}0.010$ & \best{$0.394{\pm}0.003$} \\
 & SKCM~\tiny{Skin} & $0.632{\pm}0.010$ & $0.510{\pm}0.015$ & $0.639{\pm}0.015$ & $0.471{\pm}0.031$ & \best{$0.694{\pm}0.001$} \\
\cmidrule(lr){2-7}
 & \textbf{Average} & $0.389$ & $0.308$ & $0.413$ & $0.288$ & \best{$0.463$} \\
\midrule
\multirow{6}{*}{\rotatebox[origin=c]{90}{\textbf{\shortstack{CONCH\\(512-d)}}}} & IDC~\tiny{Breast} & $0.515{\pm}0.007$ & $0.264{\pm}0.018$ & $0.496{\pm}0.011$ & $0.396{\pm}0.011$ & \best{$0.551{\pm}0.004$} \\
 & CCRCC~\tiny{Kidney} & $0.160{\pm}0.010$ & $0.126{\pm}0.026$ & $0.141{\pm}0.012$ & $0.078{\pm}0.001$ & \best{$0.222{\pm}0.010$} \\
 & PAAD~\tiny{Pancreas} & $0.372{\pm}0.035$ & $0.186{\pm}0.035$ & $0.384{\pm}0.033$ & $0.251{\pm}0.028$ & \best{$0.387{\pm}0.045$} \\
 & PRAD~\tiny{Prostate} & $0.327{\pm}0.003$ & $0.322{\pm}0.009$ & $0.364{\pm}0.010$ & $0.210{\pm}0.013$ & \best{$0.406{\pm}0.006$} \\
 & SKCM~\tiny{Skin} & $0.633{\pm}0.002$ & $0.388{\pm}0.022$ & $0.633{\pm}0.005$ & $0.453{\pm}0.014$ & \best{$0.658{\pm}0.007$} \\
\cmidrule(lr){2-7}
 & \textbf{Average} & $0.401$ & $0.257$ & $0.404$ & $0.278$ & \best{$0.445$} \\
\midrule
\multirow{6}{*}{\rotatebox[origin=c]{90}{\textbf{\shortstack{UNI+CONCH\\(1536-d)}}}} & IDC~\tiny{Breast} & $0.551{\pm}0.01$ & $0.305{\pm}0.11$ & $0.519{\pm}0.00$ & $0.434{\pm}0.00$ & \best{$0.582{\pm}0.008$} \\
 & CCRCC~\tiny{Kidney} & $0.163{\pm}0.02$ & $0.180{\pm}0.03$ & $0.175{\pm}0.02$ & $0.118{\pm}0.01$ & \best{$0.271{\pm}0.006$} \\
 & PAAD~\tiny{Pancreas} & $0.366{\pm}0.03$ & $0.248{\pm}0.04$ & $0.412{\pm}0.03$ & $0.233{\pm}0.02$ & \best{$0.427{\pm}0.031$} \\
 & PRAD~\tiny{Prostate} & $0.287{\pm}0.02$ & $0.323{\pm}0.01$ & $0.346{\pm}0.01$ & $0.207{\pm}0.02$ & \best{$0.404{\pm}0.003$} \\
 & SKCM~\tiny{Skin} & $0.661{\pm}0.01$ & $0.523{\pm}0.00$ & $0.650{\pm}0.00$ & $0.461{\pm}0.02$ & \best{$0.700{\pm}0.009$} \\
\cmidrule(lr){2-7}
 & \textbf{Average} & $0.406$ & $0.316$ & $0.420$ & $0.291$ & \best{$0.477$} \\
\bottomrule
\end{tabular}
\end{table*}

\section{Neighbor-Count Sensitivity}
\label{app:knbr}
We fix the spatial neighborhood to $k{=}8$ neighbors. Table~\ref{tab:knbr} reports the PCC with
$k\in\{4,6,8,10\}$ for \morph{} on the 50-gene HVG panel, holding cohorts, splits, encoder
(UNI+CONCH), and training budget fixed. The five-cohort mean is $0.470$, $0.470$, $0.477$ and $0.467$ for the four neighbor counts, a range of $0.010$.
We use $k{=}8$, which has the highest mean and the highest PCC on three of the five cohorts. The comparison uses the test folds, so the choice of $k$ is not independent of the reported accuracy; the range of $0.010$ bounds this effect, and every tested $k$ gives a mean PCC above the strongest baseline ($0.453$).

\begin{table*}[t]
\centering
\caption{\textbf{Neighbor-count sensitivity: within-organ HVG-50 PCC for \morph{}.}
Per-cohort PCC is mean $\pm$ SD over three seeds; final column is the five-cohort mean. Best per
column in \best{bold}; $\uparrow$ higher is better. The $k{=}8$ row is the default and matches
Table~\ref{tab:panel_strategy}.}
\label{tab:knbr}
\setlength{\tabcolsep}{6pt}\renewcommand{\arraystretch}{1.0}
\begin{tabular*}{\textwidth}{@{\extracolsep{\fill}}lcccccc@{}}
\toprule
Neighbors & IDC & CCRCC & PAAD & PRAD & SKCM & PCC Avg. $\uparrow$ \\
\midrule
$k{=}4$ & $0.582{\pm}0.008$ & $0.266{\pm}0.015$ & $0.422{\pm}0.040$ & $0.388{\pm}0.010$ & $0.690{\pm}0.016$ & $0.470$ \\
$k{=}6$ & \best{$0.583{\pm}0.006$} & $0.249{\pm}0.007$ & \best{$0.432{\pm}0.038$} & $0.397{\pm}0.009$ & $0.687{\pm}0.017$ & $0.470$ \\
$k{=}8$ & $0.582{\pm}0.008$ & \best{$0.271{\pm}0.006$} & $0.427{\pm}0.031$ & \best{$0.404{\pm}0.003$} & \best{$0.700{\pm}0.009$} & \best{$0.477$} \\
$k{=}10$ & $0.582{\pm}0.007$ & $0.262{\pm}0.018$ & $0.415{\pm}0.037$ & $0.379{\pm}0.024$ & $0.696{\pm}0.011$ & $0.467$ \\
\bottomrule
\end{tabular*}
\end{table*}

\section{Halting-Threshold Sensitivity}
\label{app:gamma}
At inference a spot halts at the first step with $h_i^{(t)}>\gamma$; we use $\gamma{=}0.5$.
We sweep $\gamma\in\{0.1,0.3,0.5,0.7,0.9\}$ by re-thresholding the trained
models without retraining (Table~\ref{tab:gamma_sensitivity}). A larger $\gamma$ delays halting. The five-cohort mean PCC
varies between $0.469$ and $0.477$, a range of $0.008$: it is $0.001$ lower at $\gamma{=}0.1$ and $0.008$ lower at $\gamma{=}0.9$.
The threshold $\gamma{=}0.5$ gives the highest mean PCC. The sweep uses the test folds, and the executed depth at each threshold is not reported.

\begin{table}[H]
\centering
\caption{\textbf{Halting-threshold sensitivity} (50-gene HVG panel). Five-cohort mean PCC over three seeds; the trained models are re-thresholded at inference without retraining.}
\label{tab:gamma_sensitivity}
\small
\setlength{\tabcolsep}{4.5pt}\renewcommand{\arraystretch}{1.05}
\begin{tabular}{lccccc}
\toprule
Threshold $\gamma$ & $0.1$ & $0.3$ & $0.5$ & $0.7$ & $0.9$ \\
\midrule
Mean PCC $\uparrow$ & $0.476$ & $0.474$ & \best{$0.477$} & $0.473$ & $0.469$ \\
\bottomrule
\end{tabular}
\end{table}

\section{Soft-Exit vs.\ Hard-Halt}
\label{app:softhard}
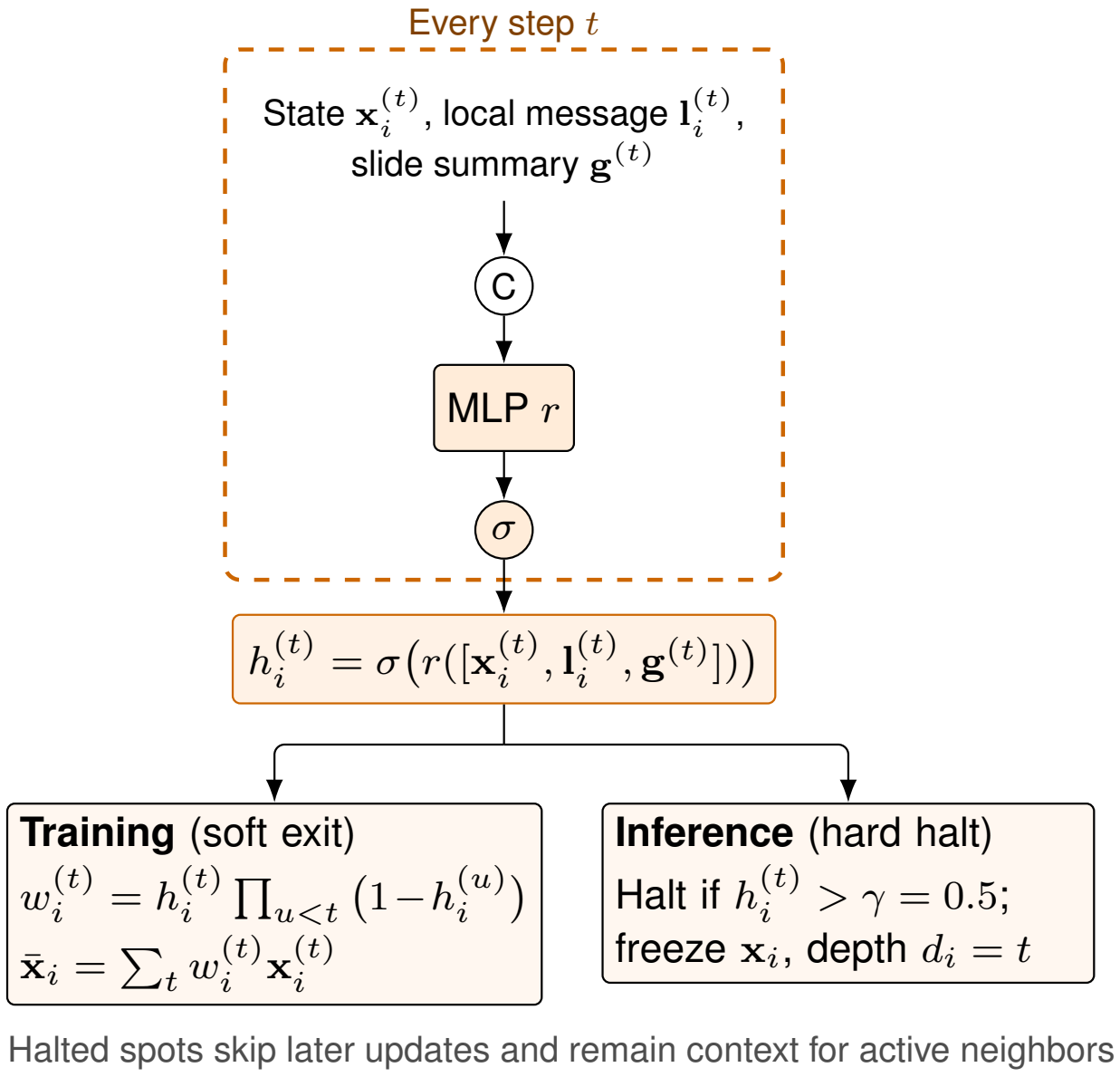
\begin{figure}[H]
\centering
\resizebox{\linewidth}{!}{%
\begin{tikzpicture}[
  font=\sffamily\footnotesize,
  >={Latex[length=1.6mm]},
  b/.style={draw,rounded corners=1.5pt,align=center,inner sep=2.5pt,minimum height=6mm,fill=white},
  op/.style={circle,draw,inner sep=0pt,minimum size=4mm},
  grp/.style={draw,dashed,rounded corners=3pt,inner sep=4pt},
  lab/.style={font=\sffamily\scriptsize},
]
% ---------- router (every step) ----------
\node[lab,align=center] (ins) at (3.35,0.05) {State $\mathbf x_i^{(t)}$, local message $\mathbf l_i^{(t)}$,\\slide summary $\mathbf g^{(t)}$};
\node[op] (cat) at (3.35,-1.0) {\scriptsize C};
\draw[->] (ins) -- (cat);
\node[b,fill=orange!15] (mlp) at (3.35,-1.85) {MLP $r$};
\node[op,fill=orange!15] (sig) at (3.35,-2.7) {$\sigma$};
\draw[->] (cat) -- (mlp);
\draw[->] (mlp) -- (sig);
\node[grp,draw=orange!80!black,line width=0.8pt,fit=(ins)(cat)(mlp)(sig),label={[lab,text=orange!50!black,anchor=south,inner sep=1pt]north:Every step $t$}] (gR) {};
% ---------- halting probability ----------
\node[draw=orange!80!black,rounded corners=1.5pt,fill=orange!10,inner sep=3pt] (heq) at (3.35,-3.6) {$h_i^{(t)}=\sigma\big(r([\mathbf x_i^{(t)},\mathbf l_i^{(t)},\mathbf g^{(t)}])\big)$};
\draw[->] (sig.south) -- (heq.north);
\coordinate (sp) at ($(heq.south)+(0,-0.28)$);
\draw (heq.south) -- (sp);
% ---------- train / inference ----------
\node[b,fill=orange!6,align=left,text width=3.55cm,anchor=north] (tr) at (1.75,-4.6)
   {\textbf{Training} (soft exit)\\[1pt]
    $w_i^{(t)}=h_i^{(t)}\prod_{u<t}\big(1-h_i^{(u)}\big)$\\[1pt]
    $\bar{\mathbf x}_i=\sum_{t} w_i^{(t)}\mathbf x_i^{(t)}$};
\node[b,fill=orange!6,align=left,text width=3.25cm,anchor=north] (inf) at (5.75,-4.6)
   {\textbf{Inference} (hard halt)\\[1pt]
    Halt if $h_i^{(t)}>\gamma=0.5$;\\[1pt]
    freeze $\mathbf x_i$, depth $d_i=t$};
\draw[->,rounded corners=2pt] (sp) -| (tr.north);
\draw[->,rounded corners=2pt] (sp) -| (inf.north);
\node[lab,text=black!70,anchor=north] at (3.75,-6.1) {Halted spots skip later updates and remain context for active neighbors};
\end{tikzpicture}%
}
\caption{\textbf{Halting router.} A multilayer perceptron (MLP) reads the spot state, the local message and the slide summary at every step. Training mixes exit states with soft weights; inference halts a spot once $h_i^{(t)}>\gamma$.}
\label{fig:router}
\end{figure}

\morph{} is trained with the PonderNet soft exit (the expected-exit mixture over all $K$ steps)
but deployed with a \emph{hard}, permanent halt at $\gamma$. We evaluate
the trained models both ways (inference only). The hard-halt predictions match the soft
training path to within $0.003$ PCC per cohort and are equal on average after rounding to three decimals (mean PCC $0.477$ in both cases). Hard halting at test time therefore
does not reduce the mean accuracy, and it reduces the number of executed updates. Fig.~\ref{fig:router} summarizes the router and the two exit modes.

\section{Learned Router and Simpler Halting Rules}
\label{app:halt_policy}
We compare the learned router with three hand-written halting rules. All policies use the same trained model, image features, spatial graph and maximum depth $K{=}4$, and only the halting rule differs: (i) the \textbf{learned router} (ours); (ii) \textbf{convergence-based halting}, which halts a spot when the relative change between its consecutive states falls below a threshold, following patience-based early exit~\cite{zhou2020pabee}; (iii) \textbf{local-variance halting}, which assigns more updates to spots with higher local feature heterogeneity, following spatially adaptive computation~\cite{figurnov2017sact}; and (iv) \textbf{random halting}, which draws the depth of each spot at random, in the spirit of stochastic depth~\cite{huang2016stochastic}. Every policy is evaluated with hard halting at inference, and the threshold of each rule is selected on validation data so that its mean depth is close to that of the router (Table~\ref{tab:halt_policy}).

The rules execute $1.60$ to $1.61$ updates per spot and the router executes $1.73$. The router has the highest mean PCC ($0.477$), and the three rules are $0.015$ to $0.025$ lower. On IDC and CCRCC, every rule is within $0.006$ of the router, because almost all spots of these cohorts halt after one update under every policy. The differences arise on PAAD ($0.034$ to $0.053$ lower), PRAD ($0.001$ to $0.016$) and SKCM ($0.034$ to $0.058$). The comparison covers one mean depth per rule, and the router executes about $0.12$ more updates per spot than the rules. We report no significance test for this table.

\begin{table*}[t]
\centering
\caption{\textbf{Halting-policy comparison} (50-gene HVG panel, hard halting at inference). All policies use the trained model of \morph{} and differ only in the halting rule. PCC is the mean $\pm$ SD over three seeds, and Mean is the five-cohort average. Best per column in \best{bold} (ties included).}
\label{tab:halt_policy}
\setlength{\tabcolsep}{5pt}\renewcommand{\arraystretch}{1.05}
\resizebox{\textwidth}{!}{%
\begin{tabular}{lccccccc}
\toprule
Halting policy & Updates per spot & IDC & CCRCC & PAAD & PRAD & SKCM & Mean $\uparrow$ \\
\midrule
Random halting & $1.60$ & \best{$0.582{\pm}0.008$} & \best{$0.271{\pm}0.005$} & $0.374{\pm}0.043$ & $0.388{\pm}0.005$ & $0.657{\pm}0.007$ & $0.454$ \\
Convergence-based halting & $1.61$ & $0.580{\pm}0.007$ & $0.265{\pm}0.004$ & $0.393{\pm}0.029$ & $0.403{\pm}0.004$ & $0.666{\pm}0.013$ & $0.462$ \\
Local-variance halting & $1.60$ & \best{$0.582{\pm}0.008$} & \best{$0.271{\pm}0.005$} & $0.375{\pm}0.044$ & $0.390{\pm}0.004$ & $0.642{\pm}0.004$ & $0.452$ \\
\midrule
\rowcolor{oursrow} \morph{} (learned router) & $1.73$ & \best{$0.582{\pm}0.008$} & \best{$0.271{\pm}0.006$} & \best{$0.427{\pm}0.031$} & \best{$0.404{\pm}0.003$} & \best{$0.700{\pm}0.009$} & \best{$0.477$} \\
\bottomrule
\end{tabular}%
}
\end{table*}

\section{Fixed and Adaptive Depth: Full Numbers}
\label{app:depth_numbers}
Tables~\ref{tab:depth_tradeoff}, \ref{tab:latency_benchmark} and~\ref{tab:pareto} give the values plotted in Figs.~\ref{fig:tradeoff} and~\ref{fig:efficiency}. The single-seed update reductions in Table~\ref{tab:latency_benchmark} differ from the three-seed averages in Table~\ref{tab:depth_tradeoff}.

\begin{table}[H]
\centering\footnotesize
\caption{\textbf{Accuracy and compute on CCRCC} (HVG-50, NVIDIA A100). \morph{} has the highest PCC and the second-lowest cost. These values are plotted in Fig.~\ref{fig:efficiency}a.}
\label{tab:pareto}
\setlength{\tabcolsep}{4pt}\renewcommand{\arraystretch}{1.05}
\begin{tabular}{lcccc}
\toprule
Model & PCC $\uparrow$ & GFLOPs $\downarrow$ & Latency (ms) $\downarrow$ & Depth \\
\midrule
Fixed $K{=}1$ & $0.225$ & \best{$7.4$} & \best{$2.1$} & $1.00$ \\
Fixed $K{=}2$ & $0.234$ & $12.3$ & $3.1$ & $2.00$ \\
Fixed $K{=}3$ & $0.241$ & $17.2$ & $3.9$ & $3.00$ \\
Fixed $K{=}4$ & \underline{$0.247$} & $22.1$ & $6.0$ & $4.00$ \\
\midrule
\rowcolor{oursrow} \morph{} (ours) & \best{$0.271$} & \underline{$8.7$} & \underline{$2.7$} & $1.11$ \\
\bottomrule
\end{tabular}
\end{table}

\begin{table*}[t]
\centering
\caption{\textbf{Fixed ($K{=}4$) and adaptive depth on the three HVG panels.} PCC is the mean $\pm$ SD over three seeds; $\Delta$PCC is adaptive minus fixed. Adaptive depth is the mean number of executed updates per spot. These values are plotted in Fig.~\ref{fig:tradeoff}.}
\label{tab:depth_tradeoff}
\setlength{\tabcolsep}{6pt}\renewcommand{\arraystretch}{1.05}
\begin{tabular}{llcccrr}
\toprule
 & & \multicolumn{3}{c}{PCC} & & \\
\cmidrule(lr){3-5}
Panel & Cohort & Fixed & Adaptive & $\Delta$PCC & Adaptive depth & Update reduction \\
\midrule
\multirow{6}{*}{HVG-50} & IDC & $0.582{\pm}0.003$ & $0.582{\pm}0.008$ & $0.000$ & $1.030$ & $74.2\%$ \\
 & CCRCC & $0.247{\pm}0.010$ & $0.271{\pm}0.006$ & $+0.024$ & $1.106$ & $72.4\%$ \\
 & PAAD & $0.445{\pm}0.028$ & $0.427{\pm}0.031$ & $-0.018$ & $3.096$ & $22.6\%$ \\
 & PRAD & $0.407{\pm}0.011$ & $0.404{\pm}0.003$ & $-0.003$ & $1.508$ & $62.3\%$ \\
 & SKCM & $0.704{\pm}0.007$ & $0.700{\pm}0.009$ & $-0.004$ & $1.925$ & $51.9\%$ \\
\cmidrule(lr){2-7}
 & Average & $0.477$ & $0.477$ & $0.000$ & $1.733$ & $56.7\%$ \\
\midrule
\multirow{6}{*}{HVG-100} & IDC & $0.687{\pm}0.004$ & $0.687{\pm}0.008$ & $0.000$ & $1.004$ & $74.9\%$ \\
 & CCRCC & $0.309{\pm}0.002$ & $0.327{\pm}0.012$ & $+0.018$ & $1.290$ & $67.8\%$ \\
 & PAAD & $0.422{\pm}0.033$ & $0.412{\pm}0.036$ & $-0.010$ & $2.294$ & $42.6\%$ \\
 & PRAD & $0.438{\pm}0.009$ & $0.432{\pm}0.010$ & $-0.006$ & $2.665$ & $33.4\%$ \\
 & SKCM & $0.771{\pm}0.013$ & $0.765{\pm}0.008$ & $-0.006$ & $1.274$ & $68.2\%$ \\
\cmidrule(lr){2-7}
 & Average & $0.525$ & $0.525$ & $-0.001$ & $1.705$ & $57.4\%$ \\
\midrule
\multirow{6}{*}{HVG-150} & IDC & $0.704{\pm}0.005$ & $0.702{\pm}0.009$ & $-0.002$ & $1.036$ & $74.1\%$ \\
 & CCRCC & $0.322{\pm}0.004$ & $0.334{\pm}0.003$ & $+0.012$ & $2.260$ & $43.5\%$ \\
 & PAAD & $0.304{\pm}0.020$ & $0.290{\pm}0.025$ & $-0.014$ & $1.956$ & $51.1\%$ \\
 & PRAD & $0.460{\pm}0.007$ & $0.447{\pm}0.010$ & $-0.013$ & $1.588$ & $60.3\%$ \\
 & SKCM & $0.776{\pm}0.011$ & $0.769{\pm}0.010$ & $-0.007$ & $1.250$ & $68.7\%$ \\
\cmidrule(lr){2-7}
 & Average & $0.513$ & $0.508$ & $-0.005$ & $1.618$ & $59.6\%$ \\
\bottomrule
\end{tabular}
\end{table*}

\begin{table*}[t]
\centering
\caption{\textbf{Inference cost of fixed ($K{=}4$) and adaptive depth (NVIDIA A100, seed 1).} Updates per slide count executed block applications ($\sum_i d_i$). GFLOPs count the executed path (one multiply-accumulate is two FLOPs). Latency is the mean of per-slide medians, and speedup is fixed over adaptive latency. Spots per slide refers to the benchmarked slides. Best per metric in \best{bold}.}
\label{tab:latency_benchmark}
\setlength{\tabcolsep}{6pt}\renewcommand{\arraystretch}{1.05}
\begin{tabular}{lrrrrrrrrr}
\toprule
 & & \multicolumn{3}{c}{Updates/slide $\downarrow$} & \multicolumn{2}{c}{GFLOPs/slide $\downarrow$} & \multicolumn{3}{c}{Latency (ms) $\downarrow$} \\
\cmidrule(lr){3-5}\cmidrule(lr){6-7}\cmidrule(lr){8-10}
Cohort & Spots/slide & Fixed & Adaptive & Reduction & Fixed & Adaptive & Fixed & Adaptive & Speedup \\
\midrule
IDC & $8.9$k & $35{,}536$ & \best{$9{,}004$} & $74.7\%$ & $63.5$ & \best{$26.6$} & $13.9$ & \best{$8.9$} & $1.56\times$ \\
CCRCC & $3.1$k & $12{,}370$ & \best{$3{,}092$} & $75.0\%$ & $22.1$ & \best{$8.7$} & $6.0$ & \best{$2.7$} & $2.22\times$ \\
PRAD & $2.7$k & $10{,}906$ & \best{$3{,}981$} & $63.5\%$ & $19.5$ & \best{$10.5$} & $5.1$ & \best{$3.8$} & $1.34\times$ \\
PAAD & $2.5$k & $10{,}095$ & \best{$7{,}268$} & $28.0\%$ & $18.0$ & \best{$16.0$} & $5.1$ & \best{$4.7$} & $1.09\times$ \\
SKCM & $1.5$k & $6{,}068$ & \best{$2{,}634$} & $56.6\%$ & $10.8$ & \best{$7.2$} & \best{$4.7$} & $5.5$ & $0.85\times$ \\
\bottomrule
\end{tabular}
\end{table*}

\section{Fixed vs.\ Adaptive Depth under Cross-Organ Transfer}
\label{app:looo_depth}
We repeat the fixed-versus-adaptive comparison of Appendix~\ref{app:depth_numbers} in the leave-one-organ-out (LOOO) regime: a separately trained fixed-depth model that applies the shared block $K{=}4$ times to every spot, against \morph{}, both trained on the same four organs and tested on the held-out one (50-gene HVG panel, three seeds, UNI+CONCH). Unlike the within-organ regime, where adaptive depth matches fixed $K{=}4$, here adaptive depth \emph{exceeds} it by $+0.031$ mean PCC (Table~\ref{tab:looo_depth}) and is higher on three of the five held-out organs. Forcing every spot to the maximum depth appears to overfit the training organs and to transfer less well.

\begin{table}[t]
\centering
\caption{\textbf{Fixed ($K{=}4$) vs.\ adaptive depth under leave-one-organ-out transfer} (50-gene HVG panel). PCC is the mean $\pm$ SD over three seeds; each row is the held-out organ, and Mean is the five-organ average; $\Delta$ is adaptive minus fixed. Best per row in \best{bold}.}
\label{tab:looo_depth}
\small
\setlength{\tabcolsep}{4pt}\renewcommand{\arraystretch}{1.1}
\begin{tabular*}{\columnwidth}{@{\extracolsep{\fill}}lccc@{}}
\toprule
Held-out & Fixed $K{=}4$ & \morph{} & $\Delta$ \\
\midrule
IDC & $0.327{\pm}0.037$ & \best{$0.454{\pm}0.027$} & $+0.127$ \\
CCRCC & $0.084{\pm}0.001$ & \best{$0.099{\pm}0.002$} & $+0.015$ \\
PAAD & \best{$0.478{\pm}0.020$} & $0.467{\pm}0.038$ & $-0.010$ \\
PRAD & $0.068{\pm}0.028$ & \best{$0.109{\pm}0.017$} & $+0.042$ \\
SKCM & \best{$0.718{\pm}0.029$} & $0.699{\pm}0.004$ & $-0.019$ \\
\midrule
Mean & $0.335$ & \best{$0.366$} & $+0.031$ \\
\bottomrule
\end{tabular*}
\end{table}

Under transfer the router halts \emph{every} spot at depth one on all five held-out organs ($1.00$ vs.\ $4$ updates per spot), so adaptive depth is also far cheaper than fixed $K{=}4$: it executes $75\%$ fewer updates, lowers GFLOPs per slide by about $61\%$, and runs $1.7$ to $2.2\times$ faster (Table~\ref{tab:looo_efficiency}). Extra depth therefore does not merely waste computation here; it also transfers worse.

\begin{table*}[t]
\centering
\caption{\textbf{Inference cost of fixed ($K{=}4$) vs.\ adaptive depth under leave-one-organ-out transfer} (50-gene HVG panel, NVIDIA A100, seed~1). Updates are the mean executed depth per spot; GFLOPs per slide count the executed path (torch FlopCounterMode, one multiply--accumulate is two FLOPs); latency is the CUDA-synced median per slide; speedup is fixed over adaptive latency. The adaptive router halts every spot at depth one on all organs.}
\label{tab:looo_efficiency}
\setlength{\tabcolsep}{6pt}\renewcommand{\arraystretch}{1.05}
\begin{tabular*}{\textwidth}{@{\extracolsep{\fill}}l cc cc ccc@{}}
\toprule
 & \multicolumn{2}{c}{Updates/spot} & \multicolumn{2}{c}{GFLOPs/slide $\downarrow$} & \multicolumn{3}{c}{Latency (ms) $\downarrow$} \\
\cmidrule(lr){2-3}\cmidrule(lr){4-5}\cmidrule(lr){6-8}
Held-out organ & Fixed & Adaptive & Fixed & Adaptive & Fixed & Adaptive & Speedup \\
\midrule
Breast (IDC)    & $4.00$ & \best{$1.00$} & $63.4$ & \best{$24.7$} & $14.1$ & \best{$8.5$} & $1.67\times$ \\
Kidney (CCRCC)  & $4.00$ & \best{$1.00$} & $22.1$ & \best{$8.6$}  & $5.0$  & \best{$2.4$} & $2.04\times$ \\
Pancreas (PAAD) & $4.00$ & \best{$1.00$} & $18.0$ & \best{$7.0$}  & $4.1$  & \best{$2.0$} & $2.08\times$ \\
Prostate (PRAD) & $4.00$ & \best{$1.00$} & $19.4$ & \best{$7.6$}  & $4.5$  & \best{$2.2$} & $2.06\times$ \\
Skin (SKCM)     & $4.00$ & \best{$1.00$} & $10.8$ & \best{$4.2$}  & $3.5$  & \best{$1.6$} & $2.15\times$ \\
\midrule
Mean            & $4.00$ & \best{$1.00$} & $26.7$ & \best{$10.4$} & $6.2$  & \best{$3.3$} & $1.87\times$ \\
\bottomrule
\end{tabular*}
\end{table*}

\section{Depth Distribution per Cohort}
\label{app:depth_dist}
Table~\ref{tab:depth_table1} gives the full test-time depth distribution for the
adaptive model on the five cohorts.
PAAD receives more updates than IDC and CCRCC, and the mean depth varies across seeds (for example, $1.00$ to $2.06$ on PRAD). The per-cohort efficiency measurements in
Table~\ref{tab:latency_benchmark} therefore should not be extrapolated to other cohorts.

\newcommand{\depthdist}[4]{%
\begin{tikzpicture}[x=0.27mm,y=1.9mm,baseline=-0.2ex]
\pgfmathsetmacro{\depA}{#1}
\pgfmathsetmacro{\depB}{#1+#2}
\pgfmathsetmacro{\depC}{#1+#2+#3}
\pgfmathsetmacro{\depD}{#1+#2+#3+#4}
\fill[depthone] (0,0) rectangle (\depA,1);
\fill[depthtwo] (\depA,0) rectangle (\depB,1);
\fill[depththree] (\depB,0) rectangle (\depC,1);
\fill[depthfour] (\depC,0) rectangle (\depD,1);
\draw[black!30] (0,0) rectangle (100,1);
\end{tikzpicture}}

\begin{table*}[t]
\centering
\caption{\textbf{Executed depth per cohort on the 50-gene HVG panel.}
\morph{} uses eight spatial neighbors and $K{=}4$.
Values pool the test spots of three seeds, and each test spot is counted once per seed.
Bar colors: \textcolor{depthone}{\rule{5pt}{5pt}} depth 1,
\textcolor{depthtwo}{\rule{5pt}{5pt}} depth 2,
\textcolor{depththree}{\rule{5pt}{5pt}} depth 3,
\textcolor{depthfour}{\rule{5pt}{5pt}} depth 4.}
\label{tab:depth_table1}
\setlength{\tabcolsep}{3pt}\renewcommand{\arraystretch}{1.1}
\resizebox{\textwidth}{!}{%
\begin{tabular}{lrrrrrcrl}
\toprule
Cohort & Mean depth & Depth 1 & Depth 2 & Depth 3 & Depth 4 & Distribution & Test folds $\times$ seeds & Mean depth by seed 1 / 2 / 3 \\
\midrule
IDC & 1.030 & 98.6\% & 0.4\% & 0.4\% & 0.6\% & \depthdist{98.558}{0.441}{0.401}{0.599} & 12 & 1.013 / 1.032 / 1.046 \\
CCRCC & 1.106 & 92.4\% & 4.9\% & 2.4\% & 0.3\% & \depthdist{92.414}{4.869}{2.429}{0.288} & 18 & 1.000 / 1.277 / 1.041 \\
PAAD & 3.096 & 30.0\% & 0.1\% & 0.2\% & 69.7\% & \depthdist{30.031}{0.053}{0.229}{69.687} & 9 & 2.880 / 3.204 / 3.204 \\
PRAD & 1.508 & 65.7\% & 18.1\% & 16.0\% & 0.3\% & \depthdist{65.718}{18.057}{15.954}{0.271} & 6 & 1.460 / 1.000 / 2.063 \\
SKCM & 1.925 & 61.4\% & 5.6\% & 12.1\% & 20.9\% & \depthdist{61.382}{5.603}{12.118}{20.897} & 6 & 1.736 / 1.899 / 2.140 \\
\bottomrule
\end{tabular}%
}
\end{table*}

\section{Per-Spot Depth Map and Benefit Analysis}
\label{app:depth_benefit}
We give the per-depth numbers behind Fig.~\ref{fig:depth_benefit} (Section~\ref{sec:rq2}), measured on the held-out SKCM slide TENX117 (seed~1, fold~0, 50-gene HVG panel), where the executed depth spans all four values (mean $2.17$). We run the trained model with every spot kept active up to depth $K$, which yields every spot's prediction at each depth $1,\dots,K$ on the training-consistent path, and compare each spot's error at its executed depth with its error if it had halted at depth one (per-spot mean squared error over the $50$ genes). On this slide, $43\%$ of spots halt at depth one and are unchanged by definition. Of the $57\%$ the router runs deeper, $93\%$ have lower error at their executed depth than at depth one, and their mean error falls by $38\%$ (from $1.46$ to $0.91$). The reduction grows with executed depth: $23\%$ at depth two ($n{=}307$), $35\%$ at depth three ($n{=}81$) and $51\%$ at depth four ($n{=}348$). The router therefore spends updates on the spots that gain from them and halts the spots that do not.

\section{Computation Resources and Training}
\label{app:compute}
All experiments ran on a shared GPU cluster. Feature extraction and training used NVIDIA GPUs with
compute capability sm\_80 or newer (A100 80\,GB, A100-PCIe, L40s and H200).
\begin{itemize}[nosep,leftmargin=1.4em]
\item \textbf{Encoders:} frozen UNI (ViT-L/16, 1024-d) and CONCH (512-d) patch features, concatenated
to 1536-d; no encoder fine-tuning.
\item \textbf{Model:} \morph{} uses a shared local-attention and
slide-summary block with hidden width 256, four attention heads and up to four updates, and it predicts a whole slide in one
forward pass, without iterative sampling.
\item \textbf{Training:} AdamW with a cosine schedule, 100 epochs with early stopping (patience~20),
nested validation, and a correlation-aware objective; three seeds per configuration.
\item \textbf{Cost per update:} in Table~\ref{tab:pareto}, one additional update on a CCRCC slide ($3.1$k spots) costs $4.9$ GFLOPs, about $0.8$ million multiply-accumulates per spot. This value is consistent with the $12c^2$ multiply-accumulates of the four attention projections and the FFN at $c{=}256$, and it does not depend on $N$. All-to-all attention would add about $Nc$ multiply-accumulates per spot, which exceeds $12c^2$ only for slides with more than $12c\approx3{,}100$ spots.
\end{itemize}

\end{document}